\ifdefined\pdftexversion\pdfoutput=1\fi
\documentclass[10pt]{article}
\usepackage[formal,twocol,navheader]{zihan}
\zsetnav[app:encoder]{sec:intro/Intro, sec:method/Framework, sec:results/Findings, sec:analysis/Mechanism,
  sec:practice/Deployment, sec:related/Related, sec:discussion/Discussion}

\usepackage{multirow}
\usepackage{tabularx}
\usepackage{url}
\usepackage{colortbl}
\usepackage{array}
\usepackage{float}
\usepackage{placeins}
\usepackage{adjustbox}
\graphicspath{{figures/}}

\newtheorem{proposition}{Proposition}
\newtheorem{lemma}{Lemma}
\title{Decodable Is Not Clusterable: Lessons from Self-Supervised Spike Sorting}
\shorttitle{Decodable Is Not Clusterable}
\renewcommand{\zauthorsep}{\hskip 1em plus 0.5em minus 0.2em\relax}
\authors{Zihan Jin, Dongze Ye, Shawn Li, Yue Zhao, Dong Song}
\affiliations{University of Southern California}
\date{December 2026}
\codeurl{\url{https://github.com/spike-sorting-END2END/spikessl}}
\dataurl{\url{https://huggingface.co/datasets/Zihan-Zoe/spikessl}}
\email{\href{mailto:zihanjin@usc.edu}{zihanjin@usc.edu}}

\begin{document}
\maketitle

\begin{abstract}
Spike sorting assigns each spike to the neuron that fired it without knowing the number of neurons $K$, yet learned spike representations are developed and evaluated with $K$ given. This misses what sorting needs, because \emph{decodable is not clusterable}: with $K$ unknown, clustering recovers a neuron only if its spikes form one dense region separated from its neighbours by a low-density gap. Holding the encoder, views, data and training schedule fixed, four self-supervised objectives differ by less than two points in linear-probe accuracy yet seventeen-fold in the number of correctly sorted neurons. We then design each component of a self-supervised representation against these requirements: (i) neuron-centred channel tokens, position augmentation and larger local views keep the spikes of a neuron connected under probe drift and low signal-to-noise ratio (SNR); (ii) a scale-only anti-collapse objective (VICReg) replaces contrastive learning, preserving the gaps between neurons instead of repelling spikes of the same neuron; and (iii) spike location, removed as a nuisance during encoding, is fused back at clustering time to separate neurons with similar waveforms. With $K$ unknown, the representation recovers up to four times more neurons than established sorters and published learned representations. A brief unlabelled calibration on a new recording is enough for online sorting to match offline training on the full recording.
\end{abstract}

\section{Introduction}
\label{sec:intro}

Extracellular probes record the spikes of hundreds of neurons simultaneously, linking single-neuron activity to behaviour \citep{steinmetz2019,steinmetz2021} and enabling closed-loop neurotechnology from responsive stimulation to speech neuroprostheses \citep{morrell2011,scangos2021,willett2023}. Because each electrode senses multiple nearby neurons, spikes must be \emph{sorted} into units without knowing how many units $K$ are present \citep{lewicki1998,buccino2022,pachitariu2024}. Beyond neuroscience, spike sorting is an ideal scientific testbed for general self-supervised representation learning: ground-truth latent identities exist in biophysically realistic simulations \citep{buccino2020}, large curated real benchmarks exist with $K = 400$ \citep{vishnubhotla2023}, and the physical nuisances that separate instances of the same class (noise, probe drift, waveform collisions, amplitude scaling, timing jitter) are explicitly known.

Existing learned spike representations are predominantly contrastive and are judged by linear probes or by re-sorting 10--15 units with $K$ given \citep{vishnubhotla2023,cao2025,zhang2025}. Such protocols ask whether classes are \emph{linearly separable}; real sorting requires them to be \emph{dense and separated by low-density gaps} so that density clustering (HDBSCAN; \citealt{campello2013,mcinnes2017}) recovers them with $K$ unknown. Under a strictly controlled benchmark holding encoder, data, and optimiser fixed, we find that linear probes stay within $0.953$--$0.968$ while unknown-$K$ recovery spans a seventeen-fold range ($2.6$ to $43.4$ of $100$ units).

We build a self-supervised spike-sorting framework for this setting, identify what structure its representation needs, and derive practical guidance for deployment. We make three contributions:

\begin{itemize}[leftmargin=0pt,label={},itemsep=3pt]
\item \textbf{Contribution 1: A self-supervised spike-sorting framework: larger local views and spike location} (\zref{Section}{sec:method}). The main problem for spike representations on dense probes is that drift and noise split one neuron into pieces, while similar waveforms merge neighbouring neurons. We keep each neuron connected with a $0.50$M-parameter neuron-centred channel-token encoder whose coordinates move with the neuron, nuisance-modelled augmentations, and \emph{larger local views} (\texttt{LV}) whose position augmentation forces views to match by waveform shape; and we separate look-alike neurons by removing spike location as a nuisance during encoding and fusing it back at clustering time. \texttt{LV} alone adds $46$--$112$ real neurons for every objective, and fusing location more than doubles the count ($50.7 \to 127.3$ of $400$).
\item \textbf{Contribution 2: What structure a self-supervised representation needs for spike sorting} (\zref{Sections}{sec:results}--\zref{}{sec:analysis}). The standard evaluation for spike representations cannot tell whether a representation can be sorted when $K$ is unknown. We answer this with a controlled comparison that changes only the objective, across self-supervised learning (SSL) families (SimCLR, DINO, VICReg, SIGReg), clusterers (k-means, GMM, HDBSCAN) and established sorters, and trace each failure to its mechanism. Representations with equal probe accuracy differ seventeen-fold in sorted neurons. Contrastive learning fails because it pushes apart spikes of the same neuron; VICReg preserves the gaps between neurons and sorts up to four times more neurons than existing sorters and learned representations.
\item \textbf{Contribution 3: Learning curves and scaling as practical guidance} (\zref{Section}{sec:practice}). In real-time use, a deployed sorter must handle neurons it has never seen, with little training time and no labels. We measure learning curves from $3$ to $270$ epochs, scaling with width and data composition, transfer to unseen neurons and recordings, and unlabelled calibration on the target recording. Pretrain on many neurons rather than many spikes per neuron, and train for about $90$ epochs; on a new recording, a brief unlabelled calibration lets online sorting match offline training.
\end{itemize}

\section{Framework and Experimental Setup}
\label{sec:setup}\label{sec:method}

\begin{figure*}[t]
\centering
\includegraphics[width=\textwidth]{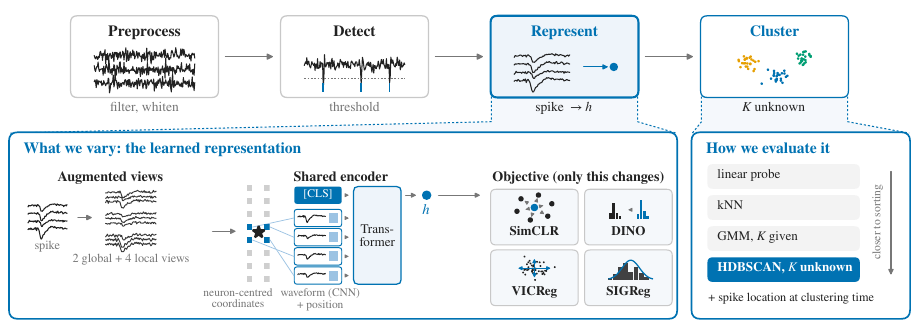}
\caption{Top: the four stages of spike sorting. Bottom left: we study the representation stage. Each spike yields augmented views, including two position augmentations (drift and origin jitter); a shared channel-token encoder with neuron-centred coordinates maps each view to the representation $h$ (clustered at test time); only the self-supervised objective or augmentation set changes between methods. Bottom right: each representation is evaluated under four protocols of increasing demand, ending with HDBSCAN with $K$ unknown, optionally with the spike location appended.}
\label{fig:teaser}
\end{figure*}

\textbf{Controlled protocol.} Every SSL objective is trained from scratch with the exact same encoder, views, data, batch size ($256$), and optimiser (AdamW, 30 epochs; \zref{Appendix}{app:encoder}); only the objective (with its projector) or the augmentation set changes (\zref{Table}{tab:obj}). We evaluate on two benchmarks (\zref{Appendix}{app:data}): (i) a 600-s, 128-channel drifting Neuropixels simulation ($100$ units, $\pm 20\,\mu$m zig-zag drift; \citealt{buccino2020}), trained unlabelled on the first 80\% and evaluated on 20,000 spikes; and (ii) the real 400-unit International Brain Laboratory (IBL) benchmark \citep{internationalbrainlaboratory2025} released with CEED \citep{vishnubhotla2023} (200 train / 200 test spikes per unit across two sessions, trained without labels). All hyperparameters are selected on simulation and applied directly to IBL without retuning. Representations $h$ are standardised and projected to 10 principal components, then evaluated by a \emph{linear probe}, \emph{GMM} and \emph{k-means} given $K$, and default \emph{HDBSCAN} with $K$ unknown (Hungarian matching; a ground-truth unit, i.e.\ a neuron, counts as recovered (correctly sorted) if its accuracy $\mathrm{TP}/(\mathrm{TP}+\mathrm{FN}+\mathrm{FP}) \ge 0.8$; means over 3--5 seeds).

\begin{table}[t]
\centering
\small
\setlength{\tabcolsep}{3pt}
\begin{adjustbox}{max width=\columnwidth}
\begin{tabular}{lp{3.6cm}l}
\toprule
Objective & Constraint on the distribution of $z$ & Setting \\
\midrule
SimCLR & uniform: repels all other spikes & $\tau$ = 0.1, 0.5 \\
MoCo v3 & as SimCLR, momentum keys & $\tau$ = 0.2 \\
DINO & centred, sharpened prototype use & 256 prototypes \\
VICReg & scale only: unit variance, decorrelated dims; shape free & weights 25/25/1 \\
SIGReg & scale and shape: isotropic Gaussian in every direction (SIGReg) & $\lambda$ = 0.05 \\
\bottomrule
\end{tabular}
\end{adjustbox}
\caption{Self-supervised objectives compared under identical encoder, views, and optimiser: contrastive (SimCLR, \citealt{chen2020}; MoCo~v3, \citealt{chen2021}), self-distillation (DINO, \citealt{caron2021}), covariance regularisation (VICReg, \citealt{bardes2022}), and distribution matching (SIGReg, the regulariser of LeJEPA; \citealt{balestriero2025}).}
\label{tab:obj}
\end{table}

\textbf{Neuron-centred channel-token encoder.} Each spike is a 2-ms snippet (61 samples at 30\,kHz), normalised by per-channel noise. Its origin is the centre of mass estimated from the snippet, so channel coordinates are \emph{relative to the neuron} rather than the probe and move automatically with the neuron under drift. Each channel forms one token: a shared temporal CNN embeds its waveform, a Fourier encoding of its relative coordinate \citep{tancik2020} is added, and a 3-layer Transformer \citep{vaswani2017} with a \texttt{[CLS]} token outputs the 128-d representation $h$ ($0.50$M parameters; \zref{Table}{tab:enc}). Losses act on a 512-d nonlinear projector $z = g(h)$, and clustering operates on $h$.

\textbf{Physically grounded views and Larger Local Views (\texttt{LV}).}
In non-contrastive SSL, there are no explicit negative pairs; the view generator defines the positive augmentation graph that pulls spikes of the same neuron together. Each spike produces two global views (up to 24 channels within $100\,\mu$m, weak augmentation) and four local views (strong augmentation)~\citep{caron2021}. Every augmentation models a concrete recording nuisance (\zref{Figure}{fig:aug}, \zref{Table}{tab:aug}): real background noise snippets from the same recording, collisions with other spikes, amplitude scaling, temporal jitter, and two \emph{position augmentations}—\emph{drift} (re-sampling the spatial field shifted by up to $15\,\mu$m) and \emph{origin jitter} ($4\,\mu$m Gaussian origin error).

Crucially, we find that standard tiny local crops disconnect low-SNR spikes of the same neuron on dense real probes. Expanding local views to \textbf{Larger Local Views (\texttt{LV})}—up to 16 channels within $70\,\mu$m of an offset centre ($\pm 40\,\mu$m) with calibrated drift ($15\,\mu$m) and origin noise ($4\,\mu$m)—preserves spike identity across views while breaking spurious background correlations. As shown in \zref{Table}{tab:main}, \texttt{LV} is an objective-agnostic upgrade that improves \emph{every} SSL family dramatically on real IBL data.

\textbf{Complementary physical location at clustering time.}
At test time, drift-registered spike location $L$ is appended to the standardised 10-PC embedding $E$ as $[\,E/s_E,\ (L - \bar L)/s_L\,]$, where $s_E$ is the median 10-nearest-neighbour distance of $E$ divided by $\sqrt{\dim E}$ and $s_L = 5\,\mu$m is a fixed physical scale chosen once on simulation. Position thus plays a dual role: a nuisance canonicalised and augmented out during encoding, and a clean orthogonal signal fused at clustering time.

\begin{table}[t]
\centering
\small
\setlength{\tabcolsep}{3pt}
\begin{adjustbox}{max width=\columnwidth}
\begin{tabular}{lrrrr}
\toprule
 & \multicolumn{2}{c}{VICReg} & \multicolumn{2}{c}{SIGReg} \\
\cmidrule(lr){2-3}\cmidrule(lr){4-5}
Augmentations & units & $\Delta$ & units & $\Delta$ \\
\midrule
All & 43.4 & & 36.0 & \\
\midrule
\quad without noise & 41.5 & $-$1.9 & 16.5 & \textbf{$-$19.5} \\
\quad without collisions & 43.0 & $-$0.4 & 13.5 & \textbf{$-$22.5} \\
\quad without amplitude scaling & 45.0 & $+$1.6 & 36.5 & $+$0.5 \\
\quad without temporal jitter & 42.0 & $-$1.4 & 34.5 & $-$1.5 \\
\quad local views on the origin & 49.0 & $+$5.6 & 40.5 & $+$4.5 \\
\bottomrule
\end{tabular}
\end{adjustbox}
\caption{Leave-one-out waveform augmentation ablation (simulation, HDBSCAN with $K$ unknown, means over 2--5 seeds; bold: drop $> 10$ units). Without negatives, non-contrastive objectives rely on augmentations to supply within-unit compression directions—SIGReg loses up to 22.5 units when noise or collisions are removed, while VICReg is far more resilient (at most 2 units).}
\label{tab:aug_wave}
\end{table}

\textbf{What each augmentation does (\zref{Table}{tab:aug_wave}, \zref{Appendix}{app:ablation}).}\label{sec:nuisance}
\begin{itemize}[nosep,leftmargin=1.3em]
\item \emph{Position augmentation connects each unit's graph:} removing both drift and origin jitter (or using CEED's augmentations without position jitter) lets views match exact channel coordinates rather than waveform shape, collapsing \emph{all four objectives} to $0$ HDBSCAN units and dropping linear probes to $0.17$--$0.59$ (\zref{Table}{tab:aug_abl}). Either drift or origin jitter alone restores full clustering, and neuron-centred coordinates sustain gradual degradation out to $\pm 60\,\mu$m test drift where channel-space PCA collapses to $0$ units (\zref{Table}{tab:n2}).
\item \emph{Noise and collisions act through the objective:} removing them costs VICReg $\le 2$ units but SIGReg $19.5$--$22.5$ units (\zref{Table}{tab:aug_wave}), and under doubled test noise VICReg-LV retains $46\%$ of units vs.\ $11\%$ for SIGReg (\zref{Table}{tab:n1}).
\end{itemize}

\textbf{Computational footprint and open-source API.}
The framework is lightweight enough to run on a standard laboratory workstation or personal computer. The encoder has $0.50$M parameters ($1.10$M with the 512-d training projector; a checkpoint of about $4$\,MB).
\emph{Training.} Training from scratch in 32-bit precision at batch size $256$ with six views per spike peaks at $1.6$\,GB of GPU memory (about $2.2$\,GB including allocator overhead) and takes about $5$\,min for $30$ epochs on the $100$-unit simulation and $12$\,min on the $400$-unit IBL benchmark on one RTX~6000~Ada GPU.
\emph{Use on a new recording.} Only a short fine-tuning is needed: calibrating a pretrained encoder on the first $30$\,s of a session takes $366$ steps ($30$--$40$\,s) with the same memory, after which inference needs $0.42$\,GB per $1{,}024$ spikes on a GPU or runs in real time on a $4$-thread CPU (\zref{Table}{tab:latency}). Both fit on any consumer GPU with $4$\,GB of memory.
We release the encoder, view augmentations, training pipeline, and clustering interface as the Python package \texttt{spikessl} (\url{https://github.com/spike-sorting-END2END/spikessl}), which can be installed with \texttt{pip} from the repository and called directly on new recordings.

\section{Systematic Comparison and Empirical Findings}
\label{sec:decodable}\label{sec:results}

\begin{table*}[t]
\centering
\small
\setlength{\tabcolsep}{3pt}
\begin{adjustbox}{max width=\textwidth}
\begin{tabular}{lccccccccc}
\toprule
 & \multicolumn{5}{c}{Simulation (100 units)} & \multicolumn{4}{c}{IBL (400 units)} \\
\cmidrule(lr){2-6}\cmidrule(lr){7-10}
Representation & Probe & GMM & k-means & HDB & +loc & P1 & k-means & HDB & +loc \\
\midrule
CEED & 0.898 & 18.0 & 13.4 & 10.0 & 34.8 & 0.751 & 17 & 7 & 29 \\
HuiduRep & 0.204 & 0.0 & 0.0 & 0.0 & 3.8 & 0.807 & 8 & 0 & 3 \\
SimSort$^{\S}$ & 0.820 & 3 & 1 & 0 & 20 & 0.510 & 0 & 0 & 0 \\
\midrule
\multicolumn{10}{l}{\emph{Our encoder and augmentations, standard views}} \\
SimCLR, $\tau$ = 0.1 & 0.953 & 48.8 & 25.6 & 2.6 & 59.2 & 0.811 & 2.7 & 0.0 & 0.0 \\
SimCLR, $\tau$ = 0.5 & 0.968 & 59.3 & 50.3 & 32.3 & 77.0 & 0.838 & 13.7 & 1.0 & 5.0 \\
DINO & 0.957 & 51.4 & 51.6 & 33.0 & 75.4 & 0.740 & 10.7 & 1.3 & 11.3 \\
SIGReg & 0.957 & \textbf{59.4} & 52.0 & 36.0 & 76.0 & 0.824 & 12.3 & 0.3 & 3.0 \\
VICReg & 0.963 & 59.2 & 48.8 & 43.4 & 77.4 & 0.838 & 20.7 & 24.7 & 81.3 \\
\midrule
\multicolumn{10}{l}{\emph{Our encoder and augmentations, larger local views (\texttt{LV})}} \\
SimCLR-LV, $\tau$ = 0.5 & -- & -- & -- & -- & -- & \textbf{0.887} & 39.0 & 20.0 & 113.3 \\
SIGReg-LV & 0.965 & 58.7 & \textbf{59.0} & 48.0 & \textbf{78.0} & 0.864 & 41.0 & 23.0 & 115.0 \\
\rowcolor{zlav}
VICReg-LV & \textbf{0.970} & 59.2 & 58.8 & \textbf{52.8} & 76.8 & 0.855 & \textbf{58.7} & \textbf{50.7} & \textbf{127.3} \\
\bottomrule
\end{tabular}
\end{adjustbox}
\caption{Main benchmark across SSL families and published spike-sorting models (means over 3--5 seeds). Shaded: best overall. Probe: linear accuracy; GMM and k-means: units recovered ($\ge 0.8$ accuracy) given true $K$ ($K=400$ on IBL); HDB and +loc: default HDBSCAN with $K$ unknown on $h$ alone and with physical location ($s_L=5\,\mu$m); P1: CEED's 10-unit $K$-given ARI. CEED and HuiduRep are retrained on simulation with authors' code; on IBL all three baselines use released checkpoints. $^{\S}$SimSort is supervised on its own simulations and applied zero-shot.}
\label{tab:main}
\end{table*}

\begin{figure}[t]
\centering
\includegraphics[width=\linewidth]{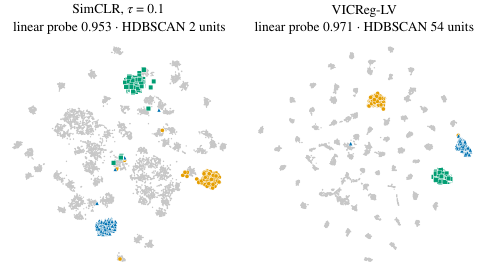}
\caption{t-SNE of $h$ for 20,000 simulated spikes, SimCLR ($\tau = 0.1$) vs.\ VICReg-LV (grey: all spikes; colour: three units). Both linearly separate the three units (probe $0.953$ vs.\ $0.970$), yet SimCLR leaves continuous dense clouds without gaps ($2.6$ vs.\ $52.8$ HDBSCAN units with $K$ unknown).}
\label{fig:decodable}
\end{figure}

\begin{table}[t]
\centering
\small
\setlength{\tabcolsep}{4pt}
\begin{adjustbox}{max width=\columnwidth}
\begin{tabular}{llc}
\toprule
Method & Features and clustering & Units \\
\midrule
Kilosort 4 & own detection, templates, graph clustering & 29 \\
SpyKING CIRCUS 2 & PCA, density clustering & 53 \\
MountainSort 5 & PCA, isosplit & 31 \\
HerdingSpikes 2 & location + PCA, mean shift & 3 (13$^{\dagger}$) \\
CEED + location & SimCLR embedding, HDBSCAN & 34.8 \\
\midrule
\rowcolor{zlav}
VICReg-LV (ours) & VICReg-LV embedding + location, HDBSCAN & \textbf{76.8} \\
\bottomrule
\end{tabular}
\end{adjustbox}
\caption{Comparison against the feature and clustering stages of established spike sorters on the 100-unit drifting simulation (same 20,000 spike times, default settings; Kilosort~4 runs its own detection). $^{\dagger}$With our drift-registered location.}
\label{tab:sorters}
\end{table}

Our controlled comparison (\zref{Tables}{tab:main} and~\zref{}{tab:sorters}, \zref{Figure}{fig:decodable}) yields four core empirical findings:

\textbf{Finding 1: Decodable is not clusterable.}
Across the four SSL objectives with standard views, linear-probe accuracy spans only $0.953$--$0.968$ and GMM given $K$ spans $48.8$--$59.4$, yet HDBSCAN with $K$ unknown spans $2.6$ to $43.4$ (rising to $52.8$ with \texttt{LV}; \zref{Table}{tab:main}). On real IBL recordings, published contrastive baselines CEED and HuiduRep achieve $0.751$ and $0.807$ ARI on 10 units with $K$ given (P1) while recovering only $7$ and $0$ of $400$ units with $K$ unknown. Benchmarks of scientific representations must therefore evaluate unknown-$K$ clustering at realistic class counts.

\textbf{Finding 2: Larger local views (\texttt{LV}) are the single largest empirical lever on real data.}
Switching from standard local crops to \texttt{LV} transforms real 400-unit IBL performance across \emph{every} SSL family: SimCLR ($\tau=0.5$) jumps from $1.0 / 5.0$ to $20.0 / 113.3$ (HDB / +loc), SIGReg jumps from $0.3 / 3.0$ to $23.0 / 115.0$, and VICReg doubles pure-embedding recovery ($24.7 \to 50.7$) and gains $+46$ units with location ($81.3 \to 127.3$). On simulation, \texttt{LV} adds $+9.4$ HDBSCAN units to VICReg and $+12.0$ to SIGReg.

\textbf{Finding 3: Different clusterers reward different embedding geometries.}
Clusterer rankings diverge sharply (\zref{Table}{tab:main}, \zref{Appendix}{app:clustering}):
\begin{itemize}[nosep,leftmargin=1.3em]
\item \emph{HDBSCAN ($K$ unknown)} requires deep low-density gaps: \textbf{VICReg-LV} dominates both simulation ($52.8$ vs.\ $48.0$ SIGReg-LV) and real IBL ($50.7$ vs.\ $23.0$ SIGReg-LV and $20.0$ SimCLR-LV).
\item \emph{k-means ($K$ given)} assumes equal spherical cluster spreads: SIGReg-LV's Gaussian shaping evens out unit spreads (CV $1.05$ vs.\ $1.43$ for VICReg; \zref{Table}{tab:cluster}), tying VICReg-LV on balanced simulation ($59.0$ vs.\ $58.8$), whereas on heterogeneous 400-unit IBL \textbf{VICReg-LV still leads k-means by $+17.7$ units} ($58.7$ vs.\ $41.0$).
\item \emph{GMM ($K$ given)} tolerates wide anisotropic clusters, masking severe loss of gaps (SimCLR $\tau=0.1$ scores $48.8$ GMM vs.\ $2.6$ HDBSCAN).
\end{itemize}

\textbf{Finding 4: VICReg-LV beats classical sorters and published SSL models by a wide margin, with complementary location fusion.}
With $K$ unknown, VICReg-LV + location recovers \textbf{$76.8$ of $100$ simulated units} (vs.\ $53$ for SpyKING CIRCUS~2, $31$ for MountainSort~5, $29$ for Kilosort~4, and $34.8$ for CEED; \zref{Table}{tab:sorters}) and \textbf{$127.3$ of $400$ real IBL units} (over $4\times$ CEED's $29$, $3$ for HuiduRep, $0$ for SimSort). Location and waveform embeddings are strictly synergistic: on IBL, location alone recovers $1$ unit and embedding alone recovers $50.7$, yet together they recover $127.3$ (\zref{Table}{tab:loc}). Coordinates also help dramatically only when paired with position augmentation ($10.3 \to 50.7$ on IBL; \zref{Table}{tab:aug_abl}). Finally, the clustering stage remains an open bottleneck: HDBSCAN hyperparameters chosen with oracle labels add up to $21$ units on simulation (\zref{Appendix}{app:clustering}), motivating dedicated unknown-$K$ clustering algorithms.

\section{Intuitive Mechanism: Pull-Together vs.\ Push-Apart}
\label{sec:analysis}\label{sec:tests}

\begin{figure}[t]
\centering
\includegraphics[width=\linewidth]{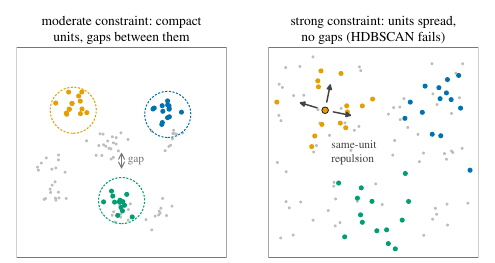}
\caption{\textbf{Intuitive geometry.} Augmentations pull spikes of the same unit together; the anti-collapse term pushes spikes apart. A scale-only constraint (left) separates units while preserving low-density gaps; excessive repulsion or unimodal Gaussian shaping (right) pushes same-unit spikes apart and closes the gaps while leaving linear separability intact.}
\label{fig:constraint}
\end{figure}

\begin{figure*}[t]
\centering
\includegraphics[width=\textwidth]{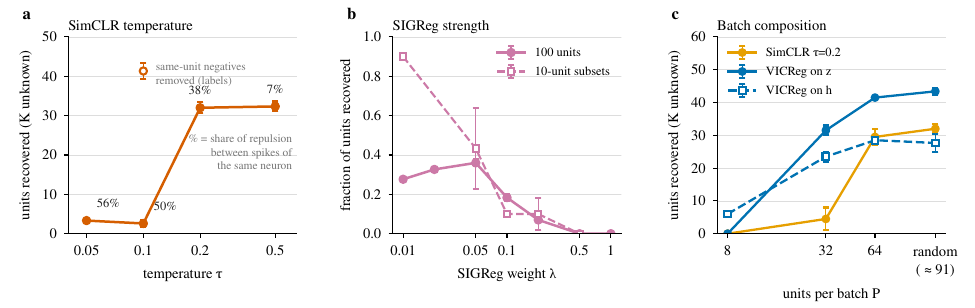}
\caption{Targeted interventions on the simulation (HDBSCAN with $K$ unknown; 2--3 seeds). (a) SimCLR temperature $\tau$ and share of repulsion hitting same-unit negatives (open marker: same-unit negatives removed with labels). (b) SIGReg weight $\lambda$ for 100 vs.\ 10 units. (c) Units per batch $P$ via PK sampling vs.\ random batches ($\approx 91$ units).}
\label{fig:mech}
\end{figure*}

One geometric picture (\zref{Figure}{fig:constraint}) explains why the SSL families separate so dramatically under unknown-$K$ clustering; concise proof sketches appear in \zref{Appendix}{app:theory}.

\begin{itemize}[leftmargin=1.2em,itemsep=3pt]
\item \textbf{Contrastive losses push apart spikes of the same unit (\zref{Figure}{fig:mech}[a]).} Same-unit spikes represent only $1.2\%$ of SimCLR's negatives, yet because they are the closest neighbours they absorb $56\%$ of the repulsive gradient at $\tau = 0.05$ (falling to $7\%$ at $\tau = 0.5$). Removing same-unit negatives with an oracle immediately restores SimCLR ($\tau = 0.1$) from $2.6 \to 41.3$ units.
\item \textbf{Second-moment regularisation preserves gaps, provided batches are diverse and a projector shields $h$ (\zref{Figure}{fig:mech}[c]).} VICReg constrains only variance and covariance—which compact, separated clusters satisfy—without repelling nearest neighbours. However, enforcing full-rank covariance on batches containing few units ($P = 8$) forces within-unit spread into excess directions ($43.4 \to 0$ units), and removing the projector loses nearly half of the units ($43.4 \to 27.7$; \zref{Table}{tab:hz}).
\item \textbf{Shape constraints (SIGReg) slow gap formation (\zref{Figure}{fig:gap}).} Matching every 1-D projection to a standard Gaussian penalises multimodal gaps directly: at 30 epochs, SIGReg leaves inter-cluster gaps $10$--$30\times$ shallower than VICReg (\zref{Table}{tab:gap}) and requires retuning $\lambda$ with $K$ (\zref{Figure}{fig:mech}[b]). Only after $9\times$ longer training (270 epochs) does the projector absorb this pressure and deepen the gaps.
\end{itemize}

\begin{figure}[t]
\centering
\includegraphics[width=\linewidth]{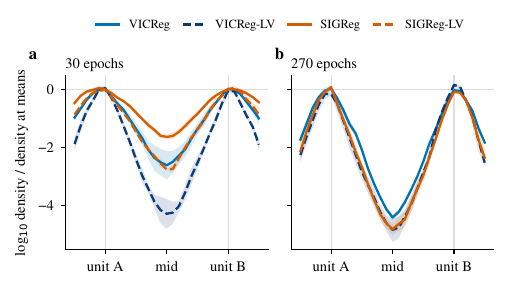}
\caption{\textbf{Density between neighbouring units} (simulation, standardised first 10 PCs of $h$, median over unit pairs, 3--5 seeds). (a) At 30 epochs SIGReg leaves gaps $\sim 10\times$ shallower than VICReg; (b) by 270 epochs the projector absorbs the Gaussian constraint and gaps deepen.}
\label{fig:gap}
\end{figure}

\section{Training, Transfer and Deployment}
\label{sec:practice}\label{sec:deploy}

Beyond spike sorting, our controlled multi-recording benchmarks isolate \textbf{what matters and what does not when scaling joint-embedding representations} across data composition, compute, model capacity, out-of-distribution (OOD) transfer to novel classes/objects, and test-time adaptation (\zref{Figures}{fig:scaling}--\zref{}{fig:calib}, \zref{Tables}{tab:hou}--\zref{}{tab:chronic}).

\begin{figure*}[t]
\centering
\includegraphics[width=\textwidth]{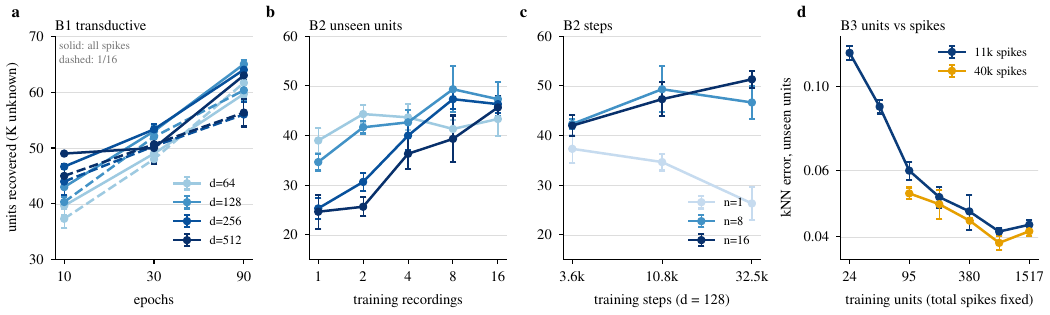}
\caption{\textbf{Scaling of joint-embedding SSL.} (a) In-distribution (transductive) scaling on the target recording: model width $d \times$ epochs, with all spikes (solid) or $1/16$ of them (dashed). (b, c) OOD scaling to 100 \emph{unseen} units after pretraining on $n$ other recordings: (b) recordings $\times$ width at 10,840 steps, (c) training steps at $d=128$. (d) Fixed total sample budget split between more distinct units vs.\ more spikes per unit (kNN error on unseen units). 3 seeds, mean $\pm$ s.d.}
\label{fig:scaling}
\end{figure*}

\begin{figure*}[t]
\centering
\includegraphics[width=0.72\textwidth]{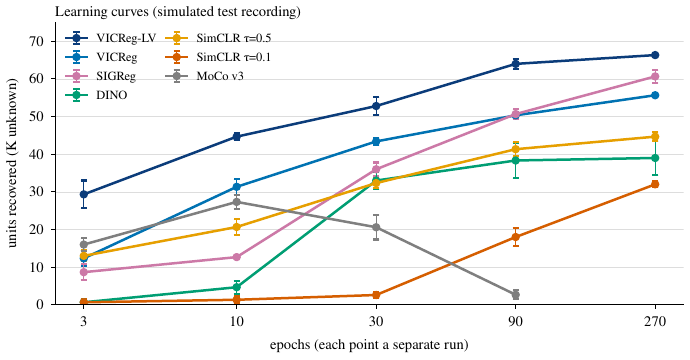}
\caption{\textbf{Compute scaling (learning curves) on the simulated recording.} HDBSCAN units recovered with $K$ unknown after 3, 10, 30, 90, and 270 epochs (each point is an independent cosine-scheduled run; 3 seeds, mean $\pm$ s.d.). VICReg-LV leads at every compute budget and saturates by 90 epochs, whereas shape-constrained and contrastive objectives lag even at 270 epochs.}
\label{fig:curves}
\end{figure*}

\subsection{Data Composition: Novel-Object Diversity Dominates Depth per Object}
\textbf{What matters for OOD generalisation is how many distinct classes/objects you pretrain on, not how many instances of each.}
Holding the total training budget fixed at $\approx 11{,}000$ spikes (\zref{Figure}{fig:scaling}[d]), training on \textbf{757 distinct units with just 15 spikes each} recovers \textbf{$42.7$ unseen units} (close to all eight full recordings at $49.3$), whereas \textbf{24 units with 438 spikes each} recover only \textbf{$10.0$ unseen units}. Across $24$--$757$ training units, OOD error falls along a consistent power law (exponent $0.1$--$0.3$) before hitting an irreducible test-recording noise floor (kNN error $0.036$--$0.039$).

\begin{ztitled}{Lesson 1 (Data Curation)}
When scaling pretraining corpora for joint-embedding models aimed at OOD or novel-object transfer, \textbf{expanding semantic/object diversity} (number of distinct concepts, scenes, or entities) yields far steeper scaling gains than collecting deeper views of already-seen objects. A handful of instances per object ($\sim 15$--$20$) already saturates within-object invariance.
\end{ztitled}

\subsection{Compute \& Width: Training Length Limits In-Distribution; Capacity Must Co-Scale with Diversity for OOD}
\begin{itemize}[nosep,leftmargin=1.3em]
\item \textbf{In-distribution (transductive) scaling (\zref{Figures}{fig:scaling}[a], \zref{}{fig:curves}):} \emph{Training duration} is the dominant lever: going from 10 to 90 epochs adds $15$--$22$ units across every model width and data fraction. VICReg-LV leads at every budget ($29.3$ at 3 epochs, saturating at $64.0$ by 90 epochs and $66.3$ at 270), whereas SIGReg ($60.7$), standard VICReg ($55.7$), SimCLR ($32.0$--$44.7$), and DINO ($39.0$) remain behind even at 270 epochs, and MoCo~v3 actively degrades with training without dimensional collapse (\zref{Appendix}{app:moco}). Surprisingly, model width helps only under short training (10 epochs: $39.7 \to 49.0$ from $d=64$ to $512$), and using only $1/16$ of spikes ($\approx 20$/unit) matches full data at $d=64$ ($61.7$ vs.\ $59.7$) while wide models ($d \ge 256$) overfit.
\item \textbf{OOD scaling (\zref{Figure}{fig:scaling}[b--c]):} Optimal width and step budget \emph{grow strictly with training diversity}. On one recording ($95$ units), narrow models win ($39.0$ at $d=64$ vs.\ $24.7$ at $d=512$) and longer training hurts ($37.3 \to 26.3$, memorising the 95 units). On 16 recordings ($1{,}517$ units), $d=512$ gains $+21$ units and longer training monotonically helps ($42.0 \to 47.3 \to 51.3$ at 3.6k, 10.8k, 32.5k steps). Yet pure zero-shot OOD ($51.3$; $56.7$ supervised) still trails transductive training ($65.0$).
\end{itemize}

\subsection{OOD Diagnosis: Novel Object Identity Is Hard; Domain Shift Is Secondary}
\begin{figure*}[t]
\centering
\includegraphics[width=\textwidth]{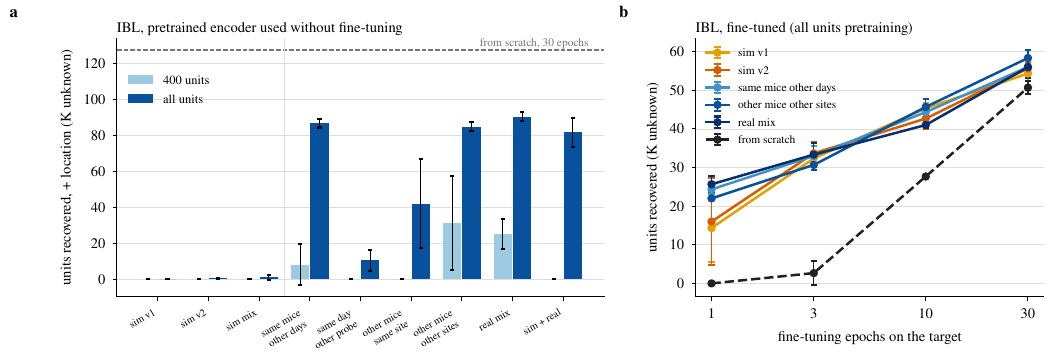}
\caption{\textbf{What to pretrain on (real IBL, 400 test units).} (a) Zero-shot transfer with location: 400 units of each source (light) vs.\ all units (dark). Real sources span same mice on other days ($8{,}164$ units), other probe of a test mouse ($689$), other mice same site ($2{,}888$), other mice other sites ($4{,}364$), and their mix; simulated sources span v1, IBL-tuned v2, and generic mixes. Dashed: 30 epochs from scratch. (b) Recovery after unlabelled fine-tuning on the target.}
\label{fig:pretrain}
\end{figure*}

\begin{table}[t]
\centering
\small
\setlength{\tabcolsep}{3pt}
\begin{adjustbox}{max width=\columnwidth}
\begin{tabular}{llcc}
\toprule
Split & Encoder trained on & Embedding & + location \\
\midrule
Random & all 400 units & 31.0 & 78.0 \\
 & the other 200 only & 8.7 & 42.0 \\
\midrule
By depth & all 400 units & 24.7 & 59.7 \\
 & the other 200 only & 4.0 & 22.3 \\
\bottomrule
\end{tabular}
\end{adjustbox}
\caption{Held-out novel units on real IBL (VICReg-LV, 200 test units, 3 seeds): even within the exact same recording and animal, holding out a unit from unlabelled training drops embedding-only recovery from $31.0 \to 8.7$ (random) and $24.7 \to 4.0$ (by depth).}
\label{tab:hou}
\end{table}

On real IBL recordings (\zref{Figure}{fig:pretrain}, \zref{Table}{tab:hou}), we disentangle \emph{domain shift} (different animal / recording site) from \emph{novel object identity} (unseen neuron):
\begin{itemize}[nosep,leftmargin=1.3em]
\item \textbf{Unseen identity $\gg$ domain shift:} splitting one mouse's 200 units in half and training on one half drops kNN accuracy by \textbf{$-0.107$} from seen to unseen units of the \emph{same} mouse, whereas crossing to a \emph{different} mouse costs only \textbf{$-0.013$} more. Similarly, holding out half of the units in the exact same recording slashes unknown-$K$ recovery from $31.0 \to 8.7$ (\zref{Table}{tab:hou}).
\item \textbf{Real diversity beats domain similarity and synthetic volume zero-shot:} without target fine-tuning (\zref{Figure}{fig:pretrain}[a]), simulation pretraining recovers $0$--$1$ units, and the most similar real source (the other probe of the same mouse on the same day, $689$ units) is the \emph{worst} real source ($10.3$ units). By contrast, diverse real sources recover $84.7$--$90.3$ units—with other mice at other sites ($84.7$) matching the same mice on other days ($86.7$), and $100$ real units from another mouse outperforming $757$ simulated units (kNN $0.62$--$0.74$ vs.\ $0.52$--$0.67$). Notably, zero-shot real pretraining already matches scratch kNN accuracy ($0.687$ vs.\ $0.697$) but lacks cluster compactness ($5.7$ vs.\ $38.3$ HDBSCAN units).
\end{itemize}

\begin{ztitled}{Lesson 2 (OOD Transfer)}
For joint-embedding representations, \textbf{zero-shot linear/kNN separability transfers easily across domains, but cluster compactness does not transfer cleanly to unseen object identities}. Real-world object diversity dominates both synthetic data volume and narrow same-domain similarity.
\end{ztitled}

\subsection{Test-Time Calibration: Brief Unsupervised Adaptation Closes Both Sim-to-Real and Chronic Gaps}
\label{sec:realtime}\label{sec:chronic}
\begin{figure*}[t]
\centering
\includegraphics[width=\textwidth]{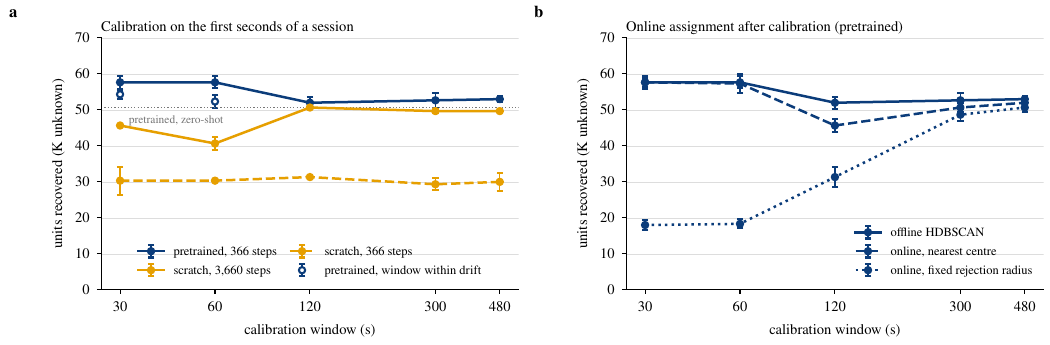}
\caption{\textbf{Unsupervised test-time calibration and real-time assignment} (simulation, evaluated on last 2 min; 3 seeds). (a) Units recovered after training on the first $t$\,s from a 16-recording pretrained encoder vs.\ scratch (open markers: drifting windows $[60,90)$ and $[60,120)$\,s). (b) Online nearest-centre assignment vs.\ offline HDBSCAN.}
\label{fig:calib}
\end{figure*}

\begin{table}[t]
\centering
\small
\setlength{\tabcolsep}{3pt}
\begin{adjustbox}{max width=\columnwidth}
\begin{tabular}{llccc}
\toprule
Device & Chunk & Median & p99 & Compute share \\
\midrule
GPU & 1 ms & 2.5 ms & 2.8 ms & 0.90 \\
GPU & 10 ms & 2.7 ms & 3.0 ms & 0.26 \\
GPU & 100 ms & 4.6 ms & 7.1 ms & 0.05 \\
CPU, 4 threads & 10 ms & 5.4 ms & 8.6 ms & 0.54 \\
CPU, 4 threads & 100 ms & 24.7 ms & 39.6 ms & 0.25 \\
CPU, 16 threads & 100 ms & 11.3 ms & 20.9 ms & 0.12 \\
\bottomrule
\end{tabular}
\end{adjustbox}
\caption{Streaming inference latency after 30-s calibration (445 spikes/s, RTX 6000 Ada). Compute share $< 1$ runs faster than real time.}
\label{tab:latency}
\end{table}

\begin{table}[t]
\centering
\small
\setlength{\tabcolsep}{3pt}
\begin{adjustbox}{max width=\columnwidth}
\begin{tabular}{lcccc}
\toprule
Strategy & Training & $r$ = 0.005 & 0.02 & 0.05 \\
\midrule
Zero-shot & none & $-$8.4 & $-$7.2 & $-$9.0 \\
Frozen day-0 model & day 0 & $-$6.7 & $-$10.1 & $-$14.6 \\
Pretrained + 30 s & 40 s & $-$2.0 & $-$1.1 & $-$2.1 \\
Scratch + 30 s & 40 s & $-$31.2 & $-$28.2 & $-$31.8 \\
Nightly update & 2 min/night & $-$3.2 & $-$6.4 & $-$11.6 \\
\quad + replay & 2 min/night & $-$2.8 & $-$3.2 & $-$5.2 \\
\quad + 30 s & + 40 s & +3.2 & +0.9 & $-$5.7 \\
\bottomrule
\end{tabular}
\end{adjustbox}
\caption{14-day simulated chronic implant: units recovered with $K$ unknown minus the same-day offline upper bound across daily unit-turnover rates $r \in \{0.5\%, 2\%, 5\%\}$ (mean over days 1, 5, 14 and 3 seeds).}
\label{tab:chronic}
\end{table}

\begin{itemize}[nosep,leftmargin=1.3em]
\item \textbf{Any pretraining source + unlabelled fine-tuning wins (\zref{Figure}{fig:pretrain}[b]):} after unlabelled fine-tuning on the target IBL recording, \emph{every} pretrained source—including pure simulation ($0$--$1$ zero-shot!)—reaches $52$--$59$ embedding units ($+2$ to $+8$ over scratch). One fine-tuning epoch ($\approx 25$\,s) from simulation already hits $91$ units (+loc, matching 10 epochs from scratch), and 30 epochs reach \textbf{$133.3$ units} (+loc), our highest overall IBL score. However, units held out from fine-tuning stay at $5$--$10$ units: the encoder must observe unlabelled examples of the target objects to compact their clusters.
\item \textbf{30-second test-time calibration enables real-time streaming (\zref{Figure}{fig:calib}, \zref{Table}{tab:latency}):} starting from a pretrained encoder, 366 steps ($\approx 30$--$40$\,s) on the first $30$\,s of a session recovers $57.7$ units—outperforming training from scratch on $480$\,s ($49.7$). Online nearest-centre assignment matches offline HDBSCAN ($57.7$ vs.\ $57.7$) in \textbf{$2.7$\,ms} per 10-ms chunk on one GPU ($\approx 13$\,ms end-to-end, $0.26\times$ real time; up to $9{,}600$ spikes/s in 100-ms chunks; $5.4$\,ms on 4 CPU threads). Calibration is precisely where SIGReg's slower gap formation hurts most.
\item \textbf{14-day chronic stability (\zref{Table}{tab:chronic}):} a frozen day-0 encoder loses $6.7$--$14.6$ units under daily neuron turnover, and unregularised nightly fine-tuning drifts toward old units ($-11.6$ at $r=0.05$, halved to $-5.2$ with pretraining replay). Re-calibrating the pretrained base encoder on the first $30$\,s of each session stays within \textbf{$1.1$--$2.1$ units} of full offline training across all 14 days with zero stored prior sessions.
\end{itemize}

\begin{ztitled}{Lesson 3 (Sim-to-Real \& Test-Time Adaptation)}
Even when synthetic pretraining fails completely zero-shot, it provides a strong geometric initialisation: \textbf{brief unlabelled test-time calibration on the target distribution bridges the sim-to-real gap far more effectively than scaling zero-shot pretraining alone}.
\end{ztitled}

\section{Related Work}
\label{sec:related}

\textbf{Spike sorting.} Classical pipelines combine detection, hand-crafted features, and clustering \citep{lewicki1998,quianquiroga2012,rey2015,carlson2019,buccino2022}, with modern dense-probe sorters adding template matching and drift registration \citep{pachitariu2016,yger2018,pachitariu2024,garcia2024,steinmetz2021,windolf2023}. Learned spike encoders span autoencoders \citep{eom2021,ardelean2023}, supervised models \citep{zhang2025}, and contrastive embeddings \citep{vishnubhotla2023,cao2025,brockhoff2025,qian2022}. Prior deep-clustering studies fix the representation and vary the clusterer \citep{ardelean2025}; we do the reverse.

\textbf{Self-supervised objectives and scaling.} Contrastive losses balance alignment and uniformity \citep{wang2020,wang2021} but suffer from same-class false negatives \citep{arora2019,saunshi2022,chuang2020}. Non-contrastive objectives regularise second moments \citep{bardes2022,zbontar2021}, self-distil onto prototypes \citep{caron2021,oquab2024}, or match isotropic Gaussians \citep{balestriero2025}, whose optimality for structured clustering has recently been questioned \citep{das2026,tandon2026}. Our empirical scaling study complements vision SSL scaling laws by cleanly isolating object diversity vs.\ depth, novel identity vs.\ domain shift, and test-time calibration under exact ground-truth $K$.

\section{Discussion and Conclusion}
\label{sec:discussion}

\textbf{Limitations.} Our evaluation uses ground-truth spike times (spike detection is outside scope) and treats collisions as nuisances rather than deconvolving overlapping templates \citep{pachitariu2024,pillow2013,ekanadham2014}. IBL labels come from curated Kilosort outputs, and the real-time and chronic benchmarks are simulated. These findings are established on spike data; whether they hold for other domains with unknown $K$ is open.

\textbf{Conclusion.} Clusterability with an unknown number of units is governed by three empirical principles: (1) physically grounded view design (\texttt{LV} + position augmentations) defines which instances merge into coherent clusters; (2) scale-only non-contrastive regularisation (VICReg-LV) preserves low-density gaps far better than contrastive repulsion or Gaussian shaping, recovering $76.8/100$ simulated and $127.3/400$ real IBL units (and $133.3$ after pretraining); and (3) scaling joint-embedding representations to OOD classes is governed primarily by novel-object diversity during pretraining and brief unlabelled calibration at test time.

\bibliographystyle{plainnat}
\bibliography{references}

@article{lewicki1998,
  author = {{Lewicki}, M. S.},
  title = {{A review of methods for spike sorting: the detection and classification of neural action potentials}},
  journal = {Network: Comput. Neural Syst.},
  volume = {9},
  number = {4},
  pages = {R53--R78},
  year = {1998},
  doi = {10.1088/0954-898X/9/4/001}
}

@article{quianquiroga2012,
  author = {{Quian Quiroga}, R.},
  title = {{Spike sorting}},
  journal = {Curr. Biol.},
  volume = {22},
  number = {2},
  pages = {R45--R46},
  year = {2012},
  doi = {10.1016/j.cub.2011.11.005}
}

@article{rey2015,
  author = {{Rey}, H. G. and {Pedreira}, C. and {Quian Quiroga}, R.},
  title = {{Past, present and future of spike sorting techniques}},
  journal = {Brain Res. Bull.},
  volume = {119},
  pages = {106--117},
  year = {2015},
  doi = {10.1016/j.brainresbull.2015.04.007}
}

@article{carlson2019,
  author = {{Carlson}, D. and {Carin}, L.},
  title = {{Continuing progress of spike sorting in the era of big data}},
  journal = {Curr. Opin. Neurobiol.},
  volume = {55},
  pages = {90--96},
  year = {2019},
  doi = {10.1016/j.conb.2019.02.007}
}

@article{buccino2022,
  author = {{Buccino}, A. P. and {Garcia}, S. and {Yger}, P.},
  title = {{Spike sorting: new trends and challenges of the era of high-density probes}},
  journal = {Prog. Biomed. Eng.},
  volume = {4},
  number = {2},
  pages = {022005},
  year = {2022},
  doi = {10.1088/2516-1091/ac6b96}
}

@article{steinmetz2019,
  author = {{Steinmetz}, N. A. and {Zatka-Haas}, P. and {Carandini}, M. and {Harris}, K. D.},
  title = {{Distributed coding of choice, action and engagement across the mouse brain}},
  journal = {Nature},
  volume = {576},
  number = {7786},
  pages = {266--273},
  year = {2019},
  doi = {10.1038/s41586-019-1787-x}
}

@article{steinmetz2021,
  author = {{Steinmetz}, N. A. and others},
  title = {{Neuropixels 2.0: a miniaturized high-density probe for stable, long-term brain recordings}},
  journal = {Science},
  volume = {372},
  pages = {eabf4588},
  year = {2021},
  doi = {10.1126/science.abf4588}
}

@article{internationalbrainlaboratory2025,
  author = {{International Brain Laboratory} and others},
  title = {{A brain-wide map of neural activity during complex behaviour}},
  journal = {Nature},
  volume = {645},
  pages = {177--191},
  year = {2025},
  doi = {10.1038/s41586-025-09235-0}
}

@inproceedings{windolf2023,
  author = {{Windolf}, C. and others},
  title = {{Robust online multiband drift estimation in electrophysiology data}},
  booktitle = {Proceedings of the IEEE International Conference on Acoustics, Speech and Signal Processing (ICASSP)},
  year = {2023},
  doi = {10.1109/ICASSP49357.2023.10095487}
}

@article{garcia2024,
  author = {{Garcia}, S. and {Windolf}, C. and {Boussard}, J. and {Dichter}, B. and {Buccino}, A. P. and {Yger}, P.},
  title = {{A modular implementation to handle and benchmark drift correction for high-density extracellular recordings}},
  journal = {eNeuro},
  year = {2024},
  doi = {10.1523/ENEURO.0229-23.2023}
}

@article{pillow2013,
  author = {{Pillow}, J. W. and {Shlens}, J. and {Chichilnisky}, E. J. and {Simoncelli}, E. P.},
  title = {{A model-based spike sorting algorithm for removing correlation artifacts in multi-neuron recordings}},
  journal = {PLoS ONE},
  volume = {8},
  number = {5},
  pages = {e62123},
  year = {2013},
  doi = {10.1371/journal.pone.0062123}
}

@article{ekanadham2014,
  author = {{Ekanadham}, C. and {Tranchina}, D. and {Simoncelli}, E. P.},
  title = {{A unified framework and method for automatic neural spike identification}},
  journal = {J. Neurosci. Methods},
  volume = {222},
  pages = {47--55},
  year = {2014},
  doi = {10.1016/j.jneumeth.2013.10.001}
}

@article{internationalbrainlaboratory2025repro,
  author = {{International Brain Laboratory} and others},
  title = {{Reproducibility of in vivo electrophysiological measurements in mice}},
  journal = {eLife},
  volume = {13},
  pages = {RP100840},
  year = {2025},
  doi = {10.7554/eLife.100840}
}

@inproceedings{campello2013,
  author = {{Campello}, R. J. G. B. and {Moulavi}, D. and {Sander}, J.},
  title = {{Density-based clustering based on hierarchical density estimates}},
  booktitle = {Pacific-Asia Conference on Knowledge Discovery and Data Mining (PAKDD)},
  series = {LNCS},
  volume = {7819},
  pages = {160--172},
  year = {2013},
  doi = {10.1007/978-3-642-37456-2\_14},
  checknote = {dagger}
}

@article{mcinnes2017,
  author = {{McInnes}, L. and {Healy}, J. and {Astels}, S.},
  title = {{hdbscan: hierarchical density based clustering}},
  journal = {JOSS},
  volume = {2},
  pages = {205},
  year = {2017},
  doi = {10.21105/joss.00205}
}

@article{ardelean2025,
  author = {{Ardelean}, E. R. and {Portase}, R. L.},
  title = {{A study of deep clustering in spike sorting}},
  journal = {Neuroinformatics},
  volume = {23},
  pages = {51},
  year = {2025},
  doi = {10.1007/s12021-025-09751-4}
}

@inproceedings{pachitariu2016,
  author = {{Pachitariu}, M. and {Steinmetz}, N. and {Kadir}, S. and {Carandini}, M. and {Harris}, K. D.},
  title = {{Fast and accurate spike sorting of high-channel count probes with KiloSort}},
  booktitle = {Advances in Neural Information Processing Systems (NeurIPS)},
  volume = {29},
  year = {2016}
}

@article{pachitariu2024,
  author = {{Pachitariu}, M. and {Sridhar}, S. and {Pennington}, J. and {Stringer}, C.},
  title = {{Spike sorting with Kilosort4}},
  journal = {Nat. Methods},
  volume = {21},
  pages = {914--921},
  year = {2024},
  doi = {10.1038/s41592-024-02232-7}
}

@article{yger2018,
  author = {{Yger}, P. and others},
  title = {{A spike sorting toolbox for up to thousands of electrodes validated with ground truth recordings in vitro and in vivo}},
  journal = {eLife},
  volume = {7},
  pages = {e34518},
  year = {2018},
  doi = {10.7554/eLife.34518}
}

@article{buccino2020,
  author = {{Buccino}, A. P. and others},
  title = {{SpikeInterface, a unified framework for spike sorting}},
  journal = {eLife},
  volume = {9},
  pages = {e61834},
  year = {2020},
  doi = {10.7554/eLife.61834},
  checknote = {ddagger (low agreement between sorters)}
}

@article{magland2020,
  author = {{Magland}, J. and others},
  title = {{SpikeForest, reproducible web-facing ground-truth validation of automated neural spike sorters}},
  journal = {eLife},
  volume = {9},
  pages = {e55167},
  year = {2020},
  doi = {10.7554/eLife.55167}
}

@inproceedings{vishnubhotla2023,
  author = {{Vishnubhotla}, A. and {Loh}, C. and {Srivastava}, A. and {Paninski}, L. and {Hurwitz}, C.},
  title = {{Towards robust and generalizable representations of extracellular data using contrastive learning}},
  booktitle = {Advances in Neural Information Processing Systems (NeurIPS)},
  volume = {36},
  year = {2023}
}

@inproceedings{cao2025,
  author = {{Cao}, F. and {Feng}, Z. and {Zhang}, J. and {Shi}, W.},
  title = {{HuiduRep: a robust self-supervised framework for learning neural representations from extracellular recordings}},
  booktitle = {Proceedings of the AAAI Conference on Artificial Intelligence (AAAI)},
  volume = {40},
  pages = {17374--17383},
  year = {2026},
  eprint = {2507.17224},
  archivePrefix = {arXiv}
}

@inproceedings{zhang2025,
  author = {{Zhang}, Y. and {Han}, D. and {Wang}, Y. and {Lv}, Z. and {Gu}, Y. and {Li}, D.},
  title = {{SimSort: a data-driven framework for spike sorting by large-scale electrophysiology simulation}},
  booktitle = {Advances in Neural Information Processing Systems (NeurIPS)},
  year = {2025},
  eprint = {2502.03198},
  archivePrefix = {arXiv}
}

@article{brockhoff2025,
  author = {{Brockhoff}, M. and others},
  title = {{PseudoSorter: a self-supervised spike sorting approach applied to reveal Tau-induced reductions in neuronal activity}},
  journal = {Sci. Adv.},
  volume = {11},
  pages = {eadr4155},
  year = {2025},
  doi = {10.1126/sciadv.adr4155}
}

@article{eom2021,
  author = {{Eom}, J. and others},
  title = {{Deep-learned spike representations and sorting via an ensemble of auto-encoders}},
  journal = {Neural Netw.},
  volume = {134},
  pages = {131--142},
  year = {2021},
  doi = {10.1016/j.neunet.2020.11.009}
}

@article{ardelean2023,
  author = {{Ardelean}, E.-R. and {Copor{\^\i}ie}, A. and {Ichim}, A.-M. and {D{\^\i}n{\c{s}}oreanu}, M. and {Mure{\c{s}}an}, R. C.},
  title = {{A study of autoencoders as a feature extraction technique for spike sorting}},
  journal = {PLoS ONE},
  volume = {18},
  number = {3},
  pages = {e0282810},
  year = {2023},
  doi = {10.1371/journal.pone.0282810}
}

@misc{qian2022,
  author = {{Qian}, L. and {Zheng}, S. and {Deng}, C. and {Yang}, C. and {Li}, X.},
  title = {{An adaptive contrastive learning model for spike sorting}},
  howpublished = {arXiv preprint},
  year = {2022},
  eprint = {2205.11914},
  archivePrefix = {arXiv}
}

@inproceedings{chen2020,
  author = {{Chen}, T. and {Kornblith}, S. and {Norouzi}, M. and {Hinton}, G.},
  title = {{A simple framework for contrastive learning of visual representations}},
  booktitle = {Proceedings of the International Conference on Machine Learning (ICML)},
  year = {2020},
  eprint = {2002.05709},
  archivePrefix = {arXiv}
}

@inproceedings{chen2021,
  author = {{Chen}, X. and {Xie}, S. and {He}, K.},
  title = {{An empirical study of training self-supervised vision transformers}},
  booktitle = {Proceedings of the IEEE/CVF International Conference on Computer Vision (ICCV)},
  year = {2021},
  eprint = {2104.02057},
  archivePrefix = {arXiv}
}

@inproceedings{wang2020,
  author = {{Wang}, T. and {Isola}, P.},
  title = {{Understanding contrastive representation learning through alignment and uniformity on the hypersphere}},
  booktitle = {Proceedings of the International Conference on Machine Learning (ICML)},
  year = {2020},
  eprint = {2005.10242},
  archivePrefix = {arXiv}
}

@inproceedings{wang2021,
  author = {{Wang}, F. and {Liu}, H.},
  title = {{Understanding the behaviour of contrastive loss}},
  booktitle = {Proceedings of the IEEE/CVF Conference on Computer Vision and Pattern Recognition (CVPR)},
  year = {2021},
  eprint = {2012.09740},
  archivePrefix = {arXiv}
}

@inproceedings{chuang2020,
  author = {{Chuang}, C. Y. and {Robinson}, J. and {Lin}, Y. C. and {Torralba}, A. and {Jegelka}, S.},
  title = {{Debiased contrastive learning}},
  booktitle = {Advances in Neural Information Processing Systems (NeurIPS)},
  year = {2020},
  eprint = {2007.00224},
  archivePrefix = {arXiv}
}

@inproceedings{arora2019,
  author = {{Saunshi}, N. and {Plevrakis}, O. and {Arora}, S. and {Khodak}, M. and {Khandeparkar}, H.},
  title = {{A theoretical analysis of contrastive unsupervised representation learning}},
  booktitle = {Proceedings of the International Conference on Machine Learning (ICML)},
  series = {PMLR},
  volume = {97},
  pages = {5628--5637},
  year = {2019},
  eprint = {1902.09229},
  archivePrefix = {arXiv}
}

@inproceedings{saunshi2022,
  author = {{Saunshi}, N. and others},
  title = {{Understanding contrastive learning requires incorporating inductive biases}},
  booktitle = {Proceedings of the International Conference on Machine Learning (ICML)},
  series = {PMLR},
  volume = {162},
  pages = {19250--19286},
  year = {2022},
  eprint = {2202.14037},
  archivePrefix = {arXiv}
}

@inproceedings{bardes2022,
  author = {{Bardes}, A. and {Ponce}, J. and {LeCun}, Y.},
  title = {{VICReg: variance-invariance-covariance regularization for self-supervised learning}},
  booktitle = {International Conference on Learning Representations (ICLR)},
  year = {2022},
  eprint = {2105.04906},
  archivePrefix = {arXiv}
}

@inproceedings{zbontar2021,
  author = {{Zbontar}, J. and {Jing}, L. and {Misra}, I. and {LeCun}, Y. and {Deny}, S.},
  title = {{Barlow Twins: self-supervised learning via redundancy reduction}},
  booktitle = {Proceedings of the International Conference on Machine Learning (ICML)},
  year = {2021},
  eprint = {2103.03230},
  archivePrefix = {arXiv}
}

@misc{balestriero2025,
  author = {{Balestriero}, R. and {LeCun}, Y.},
  title = {{LeJEPA: provable and scalable self-supervised learning without the heuristics}},
  howpublished = {arXiv preprint},
  year = {2025},
  eprint = {2511.08544},
  archivePrefix = {arXiv}
}

@inproceedings{caron2020,
  author = {{Caron}, M. and others},
  title = {{Unsupervised learning of visual features by contrasting cluster assignments}},
  booktitle = {Advances in Neural Information Processing Systems (NeurIPS)},
  year = {2020},
  eprint = {2006.09882},
  archivePrefix = {arXiv}
}

@inproceedings{caron2021,
  author = {{Caron}, M. and others},
  title = {{Emerging properties in self-supervised vision transformers}},
  booktitle = {Proceedings of the IEEE/CVF International Conference on Computer Vision (ICCV)},
  pages = {9650--9660},
  year = {2021},
  eprint = {2104.14294},
  archivePrefix = {arXiv}
}

@article{oquab2024,
  author = {{Oquab}, M. and others},
  title = {{DINOv2: learning robust visual features without supervision}},
  journal = {TMLR},
  year = {2024},
  eprint = {2304.07193},
  archivePrefix = {arXiv}
}

@inproceedings{asano2020,
  author = {{Asano}, Y. M. and {Rupprecht}, C. and {Vedaldi}, A.},
  title = {{Self-labelling via simultaneous clustering and representation learning}},
  booktitle = {International Conference on Learning Representations (ICLR)},
  year = {2020},
  eprint = {1911.05371},
  archivePrefix = {arXiv}
}

@inproceedings{graf2021,
  author = {{Graf}, F. and {Hofer}, C. and {Niethammer}, M. and {Kwitt}, R.},
  title = {{Dissecting supervised contrastive learning}},
  booktitle = {Proceedings of the International Conference on Machine Learning (ICML)},
  series = {PMLR},
  volume = {139},
  pages = {3821--3830},
  year = {2021},
  eprint = {2102.08817},
  archivePrefix = {arXiv}
}

@article{diaconis1984,
  author = {{Diaconis}, P. and {Freedman}, D.},
  title = {{Asymptotics of graphical projection pursuit}},
  journal = {Ann. Stat.},
  volume = {12},
  pages = {793--815},
  year = {1984},
  doi = {10.1214/aos/1176346703}
}

@article{epps1983,
  author = {{Epps}, T. W. and {Pulley}, L. B.},
  title = {{A test for normality based on the empirical characteristic function}},
  journal = {Biometrika},
  volume = {70},
  pages = {723--726},
  year = {1983},
  doi = {10.1093/biomet/70.3.723}
}

@inproceedings{tancik2020,
  author = {{Tancik}, M. and others},
  title = {{Fourier features let networks learn high frequency functions in low dimensional domains}},
  booktitle = {Advances in Neural Information Processing Systems (NeurIPS)},
  year = {2020},
  eprint = {2006.10739},
  archivePrefix = {arXiv}
}

@inproceedings{vaswani2017,
  author = {{Vaswani}, A. and others},
  title = {{Attention is all you need}},
  booktitle = {Advances in Neural Information Processing Systems (NeurIPS)},
  year = {2017},
  eprint = {1706.03762},
  archivePrefix = {arXiv}
}

@article{morrell2011,
  author = {{Morrell}, M. J. and {RNS System in Epilepsy Study Group}},
  title = {{Responsive cortical stimulation for the treatment of medically intractable partial epilepsy}},
  journal = {Neurology},
  volume = {77},
  pages = {1295--1304},
  year = {2011},
  doi = {10.1212/WNL.0b013e3182302056}
}

@article{scangos2021,
  author = {{Scangos}, K. W. and others},
  title = {{Closed-loop neuromodulation in an individual with treatment-resistant depression}},
  journal = {Nat. Med.},
  volume = {27},
  pages = {1696--1700},
  year = {2021},
  doi = {10.1038/s41591-021-01480-w}
}

@article{willett2023,
  author = {{Willett}, F. R. and others},
  title = {{A high-performance speech neuroprosthesis}},
  journal = {Nature},
  volume = {620},
  pages = {1031--1036},
  year = {2023},
  doi = {10.1038/s41586-023-06377-x}
}

@inproceedings{bojanowski2017,
  author = {{Bojanowski}, P. and {Joulin}, A.},
  title = {{Unsupervised learning by predicting noise}},
  booktitle = {Proceedings of the International Conference on Machine Learning (ICML)},
  series = {PMLR},
  volume = {70},
  pages = {517--526},
  year = {2017},
  eprint = {1704.05310},
  archivePrefix = {arXiv}
}

@inproceedings{hoffer2018,
  author = {{Hoffer}, E. and {Hubara}, I. and {Soudry}, D.},
  title = {{Fix your classifier: the marginal value of training the last weight layer}},
  booktitle = {International Conference on Learning Representations (ICLR)},
  year = {2018},
  eprint = {1801.04540},
  archivePrefix = {arXiv}
}

@inproceedings{maes2026,
  author = {{Maes}, L. and {Le Lidec}, Q. and {Scieur}, D. and {LeCun}, Y. and {Balestriero}, R.},
  title = {{LeWorldModel: Stable End-to-End Joint-Embedding Predictive Architecture from Pixels}},
  year = {2026},
  booktitle = {Advances in Neural Information Processing Systems (NeurIPS)},
  eprint = {2603.19312},
  archivePrefix = {arXiv}
}

@inproceedings{govindarajan2024,
  author = {{Govindarajan}, H. and {Sid{\'e}n}, P. and {Roll}, J. and {Lindsten}, F.},
  title = {{On partial prototype collapse in the DINO family of self-supervised methods}},
  booktitle = {British Machine Vision Conference (BMVC)},
  year = {2024},
  eprint = {2410.14060},
  archivePrefix = {arXiv}
}

@inproceedings{arteaga2026,
  author = {{Arteaga}, G. Y. and others},
  title = {{Why prototypes collapse: diagnosing and preventing partial collapse in prototypical self-supervised learning}},
  booktitle = {International Conference on Learning Representations (ICLR)},
  year = {2026},
  eprint = {2510.20108},
  archivePrefix = {arXiv}
}

@misc{tandon2026,
  title         = {{LocaLeJEPA}: Maximum Entropy Representations under Geometric Priors},
  author        = {Tandon, K. and Borgi, A. and Snopov, P. and Garc{\'i}a-Redondo, I. and D'Ascenzo, D. and Cultrera di Montesano, S. and Silvestri, F. and Li{\`o}, P. and Dominici, F. and Balestriero, R. and Battiloro, C.},
  howpublished  = {arXiv preprint},
  year          = {2026},
  eprint        = {2610.28458},
  archivePrefix = {arXiv},
  primaryClass  = {cs.LG}
}

@misc{das2026,
  title         = {{LeJEPA} Features Are Not Isotropic, and Should Not Be},
  author        = {Das, R. and Chaudhari, P.},
  howpublished  = {arXiv preprint},
  year          = {2026},
  eprint        = {2611.31216},
  archivePrefix = {arXiv},
  primaryClass  = {cs.CV}
}

\appendix

\section{Encoder and training}
\label{app:encoder}

\begin{table}[t]
\centering
\small
\setlength{\tabcolsep}{3pt}
\begin{adjustbox}{max width=\columnwidth}
\begin{tabular}{lp{5.2cm}}
\toprule
Input & 61 samples, $\leq$ 24 channels, in noise s.d.\ ($\times$0.1) \\
Temporal CNN & 3 conv.\ layers, kernel 5, 32 channels, strides 1/2/2, GELU; flattened, linear to 128 \\
Coordinates & $(x, y)/100~\mu$m, 6 Fourier frequencies $2^k\pi$, 2-layer MLP to 128 \\
Transformer & 3 pre-norm layers, $d$ = 128, 4 heads, feed-forward 256, GELU, no dropout, padding mask \\
$h$ & LayerNorm of the [CLS] output (0.50 M parameters) \\
Projector $g$ & 3-layer MLP, BatchNorm, GELU; hidden/output 256/128 (SimCLR, MoCo v3), 512/512 (VICReg), 256/64
(SIGReg); DINO head 256--64, 256 prototypes \\
Optimiser & AdamW, lr $5\times10^{-4}$, weight decay 0.04 (weights only), 2 warm-up epochs, cosine to $10^{-6}$ \\
Schedule & batch 256, 30 epochs; teacher EMA 0.996 $\to$ 1 (DINO, MoCo v3); DINO centre momentum 0.9 \\
\bottomrule
\end{tabular}
\end{adjustbox}
\caption{Encoder and optimisation, shared by all objectives.}
\label{tab:enc}
\end{table}

\textbf{Objective settings.} Hyper-parameters follow the original papers: SimCLR at $\tau$ = 0.1, the best value on
ImageNet, and 0.5, the value for CIFAR-10 \citep{chen2020}; DINO with teacher and student temperatures 0.04 and 0.1;
VICReg with weights 25/25/1; SIGReg at the recommended $\lambda$ = 0.05. Sizes are scaled down to our data: 256 DINO
prototypes instead of 65,536, a 512-wide VICReg projector instead of 8,192, and 256 SIGReg slices instead of 1,024.

All objectives use the encoder and optimiser of \zref{Table}{tab:enc}. The invariance terms of DINO and VICReg compare
each global view with every other view; LeJEPA's invariance is to the mean projection of the global views, its loss is
$(1-\lambda)\,\mathrm{inv} + \lambda\,\mathrm{SIGReg}$, and SIGReg uses the Epps--Pulley statistic of 256 random
one-dimensional projections \citep{balestriero2025}.

\textbf{Loss details.} With $V = 6$ views and $B$ spikes per batch, VICReg's invariance term is the mean squared
error between $z$ of each global view and $z$ of every other view, averaged over the $2 \times 5$ pairs; its
variance term is $\mathrm{mean}_j\,\max(0, 1 - \sqrt{\mathrm{Var}(z_j) + 10^{-4}})$ and its covariance term the
sum of squared off-diagonal covariances divided by the dimension, both computed per view and averaged over views.
SIGReg compares the empirical characteristic function of each projection with that of $\mathcal{N}(0, 1)$ on 17
points in $[0, 3]$ (trapezoid rule, Gaussian window), multiplied by the batch size; the 256 projection directions
are re-drawn at every step. The DINO teacher receives the global views and the student all views; SimCLR and MoCo
v3 use the global views as anchors and positives and the other spikes of the batch as negatives. A 30-epoch run on the simulation (31,480 training spikes)
takes about 5 minutes on one NVIDIA RTX 6000 Ada (9.6~s per epoch, 1.6~GB), and inference embeds about 160,000
spikes per second.

\section{Augmentations}
\label{app:aug}

\begin{figure*}[t]
\centering
\includegraphics[width=\textwidth]{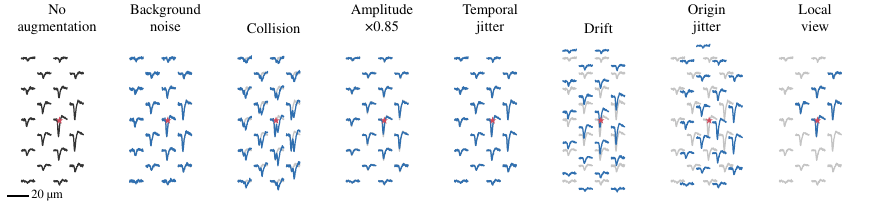}
\caption{One simulated spike under each augmentation, applied alone at local-view strength (blue), over the
un-augmented view (grey). Traces are drawn at the channel coordinates the encoder receives, relative to the
estimated origin (star). Drift moves the neuron by 30~$\mu$m along the probe: the waveforms stay near the origin
but are sampled at different relative positions. Origin jitter shifts all coordinates by the localisation error.
A local view keeps up to 10 channels around an offset centre (16 channels within 70~$\mu$m in our method).}
\label{fig:aug}
\end{figure*}

\begin{table}[t]
\centering
\small
\setlength{\tabcolsep}{3pt}
\begin{adjustbox}{max width=\columnwidth}
\begin{tabular}{lll}
\toprule
Augmentation & Global views & Local views \\
\midrule
Background noise & $\times\,U(0, 0.3)$ & $\times\,U(0.3, 1)$ \\
Collision & -- & $p$ = 0.5 \\
Amplitude scaling & $\pm$5\% & $\pm$15\% \\
Temporal jitter & $\pm$1 sample & $\pm$2 samples \\
Drift & $\pm$5~$\mu$m & $\pm$40~$\mu$m (15) \\
Origin jitter & $\sigma$ = 2~$\mu$m & $\sigma$ = 8~$\mu$m (4) \\
Channels & $\leq$ 24 within 100~$\mu$m & $\leq$ 10 within 40~$\mu$m (16, 70) \\
\bottomrule
\end{tabular}
\end{adjustbox}
\caption{Augmentation parameters; VICReg-LV values in parentheses.}
\label{tab:aug}
\end{table}

\emph{Background noise} adds a snippet of the same recording, taken at a time without a nearby spike, scaled by a
uniform factor. \emph{Amplitude scaling} multiplies the snippet by a uniform factor, and \emph{temporal jitter}
shifts it in time by a whole number of samples. A \emph{collision} adds a spike of another unit, shifted by up to $\pm$30~$\mu$m across and
$\pm$60~$\mu$m along the probe and by up to a third of the snippet in time. \emph{Drift} moves the neuron by
$\delta$ (along the probe uniform in $\pm$ the drift range, across it in $\pm$10\% of it); the field is
re-sampled at the shifted positions with a Gaussian kernel ($\sigma$ = 12~$\mu$m), applied to every view so that the
smoothing itself is not a cue. Because the origin is re-estimated on the neuron, the coordinates move with it, up to
the \emph{origin jitter}. A local view keeps the channels nearest to a centre drawn within $\pm$20~$\mu$m across
and $\pm$40~$\mu$m along the probe. The \emph{nopos} ablation sets drift and origin jitter to zero in both view
types; the CEED set uses noise $\times\,U(0, 1)$, amplitude $\pm$10\%, temporal jitter $\pm$2 samples and collisions with
$p$ = 0.4 in both view types, without position augmentation. Removing one augmentation sets it to zero in both
view types (\zref{Table}{tab:aug_wave}).

\textbf{Order and sources.} Each view is built from a superset snippet (all channels within 170~$\mu$m of the peak
channel, 2 extra samples on each side) in the order: collision, background noise, drift (field re-sampling at the
shifted positions), channel selection in the coordinates the encoder sees, amplitude scaling, and temporal jitter
as a crop of the superset; views with fewer than 4 channels in range fall back to the 4 nearest channels. Noise
snippets come from a bank of 2,000 snippets of the same recording; a channel of a bank entry counts as clean when
no spike occurs within 170~$\mu$m of it in a window around the entry, and fully clean entries are preferred.
Collision partners are drawn from a pool of 2,000 spikes of the same recording. When training uses the first 80\% of
the simulated recording, the noise bank and the collision pool are restricted to the same time range, so that no
test data enters training. The IBL benchmark contains only snippets, so its noise bank is Gaussian noise with the
spatial ($384 \times 384$) and temporal covariance of the dataset, as in CEED's own noise augmentation.

\textbf{Inference view.} At evaluation each spike is encoded once, without augmentation or re-sampling: up to 24
channels within 100~$\mu$m of the estimated origin and the centred 61-sample window.

\section{Data and evaluation}
\label{app:data}

\begin{table}[t]
\centering
\small
\setlength{\tabcolsep}{3pt}
\begin{adjustbox}{max width=\columnwidth}
\begin{tabular}{lll}
\toprule
Method & Objective & Evaluation \\
\midrule
CEED & SimCLR & 10 IBL units, $K$ given \\
HuiduRep & MoCo v3 + denoising & 10--15 units, $K$ given \\
SimSort & triplet, supervised & 10 units, $K$ given \\
VICReg-LV (ours) & VICReg & 100 / 400 units, $K$ unknown \\
\bottomrule
\end{tabular}
\end{adjustbox}
\caption{Learned spike representations and how they are evaluated. Ours is described in \zref{Section}{sec:method}.}
\label{tab:prior}
\end{table}

The evaluation recording is generated with \texttt{generate\_drifting\_recording} of SpikeInterface 0.105 (100
units, 600~s, Neuropixels 1.0 with 128 channels, zig-zag drift of $\pm$20~$\mu$m with a 200-s period from 60~s).
At most 500 spikes per unit are cached, of which the first 80\% in time (31,480) are used for training. The eight
recordings for joint training and data scaling (89--97 units each, 347,022 spikes) come from the same generator with
other seeds and unit positions. On IBL, training uses the training spikes of the 400 units without labels and
evaluation the 80,000 test spikes.

\textbf{Spike extraction.} We use the ground-truth spike times of the simulator and mimic a threshold detector.
The peak channel of a spike is the channel with the largest absolute amplitude within $\pm$3 samples of the spike
time, searched among the channels within 50~$\mu$m of its unit (as a local detector would; searching the whole
probe picks a coincident spike of another unit in about 16\% of cases). A spike is kept when this amplitude is at
least 5 noise standard deviations, and a unit is kept when at least 20 of its spikes are; at most 500 spikes per
unit are drawn at random. Snippets span 20 samples before and 40 after the spike time (0.67 and 1.33~ms), are divided
by the per-channel noise level (median absolute deviation, SpikeInterface \texttt{get\_noise\_levels}) and are
multiplied by 0.1 at the encoder input. The IBL benchmark gives 21 channels around the peak channel and 121
samples, already normalised to unit background standard deviation; we keep samples 20--84 (the trough at sample
42), which gives the same 61-sample window plus the 2-sample jitter margin, and at most 21 channels.

Clustering always uses the standardised first 10 principal components of $h$. HDBSCAN uses
\texttt{min\_cluster\_size} = 20 and default \texttt{min\_samples}; clusters are matched to units with the Hungarian
algorithm, the accuracy of a unit is $\mathrm{TP}/(\mathrm{TP}+\mathrm{FN}+\mathrm{FP})$, and noise points count as
misses. The location block is $[\,E/s_E,\ (L-\bar L)/s_L\,]$, where $E$ is the embedding, $s_E$ the median
10-nearest-neighbour distance divided by $\sqrt{\dim E}$, $L$ the drift-registered centre of mass and $s_L$ =
5~$\mu$m, chosen once on the simulation from \{5, 7.5, 10, 15, 20, 30\}~$\mu$m and kept fixed for IBL. P1 fits a
10-component full-covariance mixture with 100 random seeds; P2 averages over 100 draws of 10 units.

\textbf{Counts.} Unit counts are means over 3--5 training seeds, hence the fractional values; counts without a training
seed (location alone, and the released CEED, HuiduRep and SimSort models) come from a single run and are integers.
The \emph{best of 18} HDBSCAN settings sweeps \texttt{min\_cluster\_size} $\in$ \{10, 20, 40\} $\times$
\texttt{min\_samples} $\in$ \{1, 3, 5, 10, 20, default\} and is chosen with labels, as an upper bound.

\textbf{Spike location and drift registration.} The location of a spike is the centre of mass of its channel
peak-to-peak amplitudes within 75~$\mu$m of the peak channel, after subtracting the noise floor (the median
peak-to-peak amplitude of clean noise snippets) and clipping at zero; it is also the origin of the
channel coordinates. For the location block, the depth is registered for drift: spike depths are histogrammed in 4-s
bins, weighted by log amplitude, and each bin is shifted (up to $\pm$40~$\mu$m in 1-$\mu$m steps) to best match the
mean histogram, updated over 5 iterations. On the simulation the estimated displacement deviates from the truth by a
median of 3.0~$\mu$m.

\textbf{Test-time noise and drift.} For the experiments of \zref{Tables}{tab:n1} and~\zref{}{tab:n2}, the evaluation
recording is re-generated with the same seed, so that units, templates and spike times are identical, with the noise
level scaled by $\alpha \in$ \{0.5, 0.75, 1, 1.5, 2\} or with a zig-zag displacement between $+A$ and $-A$, $A \in$
\{0, 10, 20, 40, 60\}~$\mu$m (the training recording has $A$ = 20). Because fewer spikes pass detection at high noise,
each family is evaluated on the spikes detected in every condition, keeping units with at least 20 of the 20,000
spikes (74 units for noise, 84 for drift); these counts are not comparable with those of \zref{Table}{tab:main}.

\textbf{Pretraining, calibration and chronic data.} Real-data pretraining uses the public IBL waveform subsample \citep{internationalbrainlaboratory2025,internationalbrainlaboratory2025repro} of
insertions other than the two test recordings, converted to the CEED format (200 spikes per unit). Calibration uses an
encoder pretrained on 16 other simulated recordings (1,517 units), trained for 366 steps on the first 30~s of the test
recording and evaluated on its last two minutes. The chronic implant is simulated on days 0, 1, 2, 3, 5, 7, 10 and 14
(600~s each); each day a unit disappears and is replaced with probability $r$, the probe shifts between sessions by
10~$\mu$m (s.d.\ per session gap, cumulative), and the gain of each unit follows a log-normal random walk
(s.d.\ 0.05 per gap; new units start at gain 1). A disappearing unit is replaced by the next unit of a pool of 250,
so that 100 units are alive in every session; within each session the drift is as in the test recording. The
three turnover rates share the day-0 session and the random numbers, so a lower rate loses a subset of the units
lost at a higher rate. The offline bound trains the pretrained model on the whole session for 3,660
steps. Latency is measured on one NVIDIA RTX 6000 Ada and on 4 or 16 CPU threads, with the snippets read from a cache.

\section{Theory: proof sketches}
\label{app:theory}

\textbf{Formal statements of \zref{Section}{sec:tests}.} Prototype objectives are treated in
\zref{Appendix}{app:sigreg}.

\begin{proposition}[Contrastive objectives]
\label{prop:infonce}
Consider InfoNCE at temperature $\tau$ with batches in which a fraction $q$ of the negatives of an anchor belong to
its own unit (for independent sampling, $q = \sum_k \pi_k^2$). Let $s_{\mathrm{in}}$ and $s_{\mathrm{out}}$ be the
similarities of the anchor to a same-unit and to an other-unit negative. The share of the repulsive gradient carried
by same-unit negatives is
\begin{equation}
S = \frac{q\,\mathbb{E}[e^{s_{\mathrm{in}}/\tau}]}{q\,\mathbb{E}[e^{s_{\mathrm{in}}/\tau}] +
(1-q)\,\mathbb{E}[e^{s_{\mathrm{out}}/\tau}]}.
\label{eq:share}
\end{equation}
If $s_{\mathrm{in}} > s_{\mathrm{out}}$, $S$ falls as $\tau$ grows and rises with $q$. If the spikes of a unit are
not linked in the augmentation graph ($\omega = 0$), the population optimum does not depend on unit identity, so no
cluster structure is preserved; for $\omega > 0$ the attraction between linked spikes is opposed by a repulsion of
relative weight $S$.
\end{proposition}

\begin{lemma}[Dimension filling]
\label{lem:fill}
Let a batch contain $K_b$ units with weights $w_k$, and let the objective constrain its covariance to
$\Sigma \succeq \gamma^2 I$ in $\mathbb{R}^d$. Then
$\operatorname{tr}\Sigma_{\mathrm{within}} \geq \gamma^2 (d - K_b + 1)$. If moreover $\Sigma = \gamma^2 I$ and the
weights are equal, $C \leq K_b / (d - K_b + 1)$.
\end{lemma}

\begin{proposition}[Covariance regularisation]
\label{prop:vicreg}
(a) VICReg's variance and covariance terms vanish both for an isotropic Gaussian and for a mixture whose means
form a simplex, so the objective permits clusters but does not require them. (b) In batches of $K_b < d + 1$ units,
any configuration with zero variance and covariance terms has within-unit variance of at least $\gamma^2$ in
$d - K_b + 1$ directions (\zref{Lemma}{lem:fill}); when the total scale is bounded, as for a normalised $h$, the
clusterability falls as $d - K_b$ grows.
\end{proposition}

\begin{proposition}[Distribution matching]
\label{prop:sigreg}
SIGReg tests one-dimensional projections of the embedding against a standard Gaussian with the Epps--Pulley
statistic \citep{epps1983,balestriero2025}. (a) Along a direction that separates two units by $\Delta$ with
within-unit standard deviation $\sigma$ ($\sigma^2 + \Delta^2/4 = 1$), the characteristic function is
$e^{-t^2\sigma^2/2}\cos(t\Delta/2)$ instead of $e^{-t^2/2}$, so the statistic is strictly positive and grows with
$\Delta/\sigma$. (b) If $K$ unit means span $K - 1$ dimensions and take a share $\rho$ of the variance inside them, a
random direction sees a between-unit share of $\rho (K-1)/d$ in expectation, and for many units the projections
become Gaussian \citep{diaconis1984}; the expected penalty therefore falls with $d$ and, for $K - 1 > d$, with $K$.
(c) Since SIGReg drives $\Sigma$ to $I$, \zref{Lemma}{lem:fill} holds exactly. Effect (a)--(b) penalises clusters most
when $d < K$, effect (c) when $d \gg K_b$; the harm is smallest near $d \approx K$.
\end{proposition}

\textbf{Proof sketches.}

\textbf{\zref{Proposition}{prop:infonce}.}
\noindent\emph{Proof sketch.} The gradient of InfoNCE with respect to the anchor is
$-\tau^{-1}(z^{+} - \sum_j p_j z_j)$ with $p_j \propto e^{s_j/\tau}$; splitting the sum into same-unit and
other-unit negatives and taking expectations over the batch gives \zeqref{Eq.}{eq:share}. With $\omega = 0$ every
spike is its own class, and the asymptotic optimum of alignment and uniformity is uniform over the sphere at the
level of instances \citep{wang2020}. Replacing $\mathbb{E}[e^{s/\tau}]$ by $e^{\mathbb{E}[s]/\tau}$ is accurate only
for $\tau \geq 0.2$ (\zref{Section}{sec:tests}).

\textbf{\zref{Lemma}{lem:fill}.}
\noindent\emph{Proof sketch.} The unit means span at most $K_b - 1$ dimensions. On the orthogonal complement, of
dimension at least $d - K_b + 1$, the between-unit covariance vanishes, so all of the variance $\geq \gamma^2$ per
direction is within-unit variance. If $\Sigma = \gamma^2 I$, the between-unit trace is at most $\gamma^2(K_b - 1)$;
among $K_b$ equal-weight points with this second moment the smallest pairwise distance is largest for a regular
simplex, $\|\mu_j - \mu_k\|^2 \leq 2\gamma^2 K_b$, while the largest within-unit trace is at least the mean,
$\gamma^2 (d - K_b + 1)$. Dividing gives the bound. \hfill$\square$

\textbf{\zref{Proposition}{prop:dino}.}
\noindent The decomposition follows the analysis of self-labelling with an equipartition constraint
\citep{asano2020,caron2020}. The momentum centring of DINO only approximates the entropy term and allows a partial
collapse of the prototypes \citep{govindarajan2024,arteaga2026}, which we find on spikes when the same number of steps
covers more spikes (\zref{Table}{tab:dino}). With
labels, supervised contrastive learning links all spikes of a unit and its optimum is a simplex of the training
units \citep{graf2021}; this constrains only units seen in training (\zref{Section}{sec:practice}).

\section{SIGReg and prototype objectives}
\label{app:sigreg}

VICReg and SIGReg both constrain the distribution of the projection $z$ rather than its nearest neighbours, and with
$K$ given they perform alike. This appendix gives the evidence for the difference with $K$
unknown (\zref{Proposition}{prop:sigreg}).

\textbf{The weight depends on the unknown $K$.} SIGReg recovers 27.7, 36.0 and 18.3
units at $\lambda$ = 0.01, 0.05 and 0.1 and none from 0.5, and with 10 units instead of 100 its optimum moves from
$\lambda$ = 0.05 to 0.01 (\zref{Figure}{fig:mech}[b]). Since $K$ is unknown in sorting, the weight cannot be set in
advance.

\textbf{Equal with $K$ given, different without.} As \zref{Proposition}{prop:sigreg} predicts, SIGReg pulls each
projection towards a Gaussian, which keeps the unit means apart but opposes the gaps between units. SIGReg and VICReg
with the same larger local views are therefore equal under k-means (59.0 and 58.8 units) and differ under HDBSCAN
(48.0 against 52.8; \zref{Table}{tab:cluster}); the gap
is larger on IBL (23.0 against 50.7 units with HDBSCAN, 115.0 against 127.3 with the location block). Longer
training narrows the gap on the simulation: at 270 epochs SIGReg (default views) recovers 60.7 units against 66.3
for VICReg-LV (\zref{Figure}{fig:curves}), so VICReg mainly converges faster.

\begin{table}[t]
\centering
\small
\begin{adjustbox}{max width=\columnwidth}
\begin{tabular}{llcc}
\toprule
Epochs & Objective & Gap depth & Non-Gaussianity \\
\midrule
30 & VICReg & $10^{-2.6}$ & 27.0 \\
 & SIGReg & $10^{-1.6}$ & 18.2 \\
 & VICReg-LV & $10^{-4.3}$ & 20.8 \\
 & SIGReg-LV & $10^{-2.8}$ & 18.7 \\
\midrule
270 & VICReg & $10^{-4.4}$ & 14.0 \\
 & SIGReg & $10^{-4.8}$ & 10.1 \\
 & VICReg-LV & $10^{-4.8}$ & 18.8 \\
\bottomrule
\end{tabular}
\end{adjustbox}
\caption{Density gaps between neighbouring units (simulation, standardised first 10 principal components of $h$).
Gap depth: median ratio of the density midway between a unit and its nearest unit to the density at their means
(smaller = deeper gap). Non-Gaussianity: Epps--Pulley statistic of random projections of the whitened $h$ (smaller =
closer to an isotropic Gaussian). Means over 3--5 seeds.}
\label{tab:gap}
\end{table}

\textbf{SIGReg slows the formation of gaps between units.} On the clustering space (standardised first 10 principal components of
$h$, 20,000 evaluation spikes), we pair every unit with its nearest unit and estimate the density from the distance to
the 10th nearest spike at the midpoint of the two unit means and at the means themselves. The median ratio of the
midpoint density to the centre density is $10^{-4.3}$ for VICReg-LV and $10^{-2.8}$ for SIGReg-LV, and $10^{-2.6}$
for VICReg and $10^{-1.6}$ for SIGReg with the standard views: the gaps of SIGReg are about thirty and ten times
shallower. Its $h$ is also closer to an isotropic Gaussian (mean Epps--Pulley statistic of random projections of the
whitened $h$: 18.7 against 20.8 with the larger local views, 18.2 against 27.0 with the standard views), and its
units are looser but more even (\zref{Table}{tab:cluster}). After 270 epochs, however, the ratio is $10^{-4.8}$ for
SIGReg and $10^{-4.4}$ for VICReg with the standard views ($10^{-4.8}$ for VICReg-LV): the gaps of SIGReg are now as
deep as VICReg's, its units as tight (within-unit share 0.058 against 0.061) and no longer more even (spread CV 1.48
against 1.43), while its $h$ is the closest to a Gaussian of all (statistic 10.1 against 14.0). A Gaussian $h$ and deep
gaps are therefore compatible: SIGReg acts on $z$, and given enough training the projector absorbs it, as for the
other constraints (\zref{Table}{tab:hz}). Means over 3--5 seeds.

\textbf{Prototype objectives.} \begin{proposition}[Prototype objectives]
\label{prop:dino}
In DINO, centring approximately maximises the entropy of the marginal assignment to the $M$ prototypes and
sharpening minimises the conditional entropy, so the idealised objective maximises the mutual information between a
spike and its prototype. Its optimum is a hard partition into $M$ cells of equal mass. If the firing shares $\pi_k$
are unequal or $M \neq K$, large units are split and small units merged.
\end{proposition}

DINO recovers fewer units than VICReg in every setting we tried (at most 37.5) and uses only 27--36 of 256 prototypes
for 100 units; firing-rate imbalance alone does not explain this (\zref{Appendix}{app:tests}, \zref{Table}{tab:dino}).
Its optimum is a partition into cells of equal mass, which is also why k-means and the mixture agree for DINO (51.6
and 51.4 units).

\section{Further tests of the analysis}
\label{app:tests}

\begin{figure*}[t]
\centering
\includegraphics[width=\textwidth]{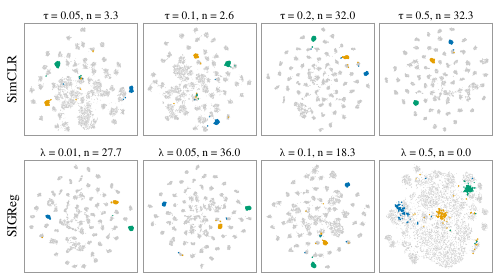}
\caption{t-SNE of $h$ (seed 0, 10,000 of the simulated evaluation spikes) across the strength of the distributional
constraint: SimCLR temperature $\tau$ (top; a smaller $\tau$ is a stronger constraint) and SIGReg weight $\lambda$
in SIGReg (bottom). Grey: all spikes; colour: the three units of \zref{Figure}{fig:decodable}; titles: units recovered
by HDBSCAN with $K$ unknown. These three units stay separable throughout, but at $\tau \leq 0.1$ and $\lambda$ = 0.5
many units merge into large regions without gaps.}
\label{fig:tsne_sweep}
\end{figure*}

We test the predictions at two levels. At the \emph{synthetic level} we optimise free embeddings
$E_i \in \mathbb{R}^d$, initialised as a well-separated mixture $E_i = \mu_{y_i} + 0.3\,\xi_i$, for 3,000 steps under
one objective with batches of 256. Positive pairs come from the augmentation graph: with probability $\omega$ the
partner of a spike is another spike of its unit. Batches are drawn at random or as $P$ units $\times$ $256/P$ spikes
(PK sampling), which sets the same-unit fraction $q \approx 1/P$. At the \emph{spike level} we use the setting of
\zref{Section}{sec:decodable}, exactly 3,660 steps (30 epochs) and 2 seeds; random-batch references are the runs of
\zref{Table}{tab:main}.

\textbf{Connectivity is necessary.} At the synthetic level, when spikes of a unit are not linked ($\omega = 0$),
InfoNCE destroys the initial clusters for every temperature and batch composition ($C$ = 0.003--0.26, no unit
recovered). When they are linked ($\omega = 0.3$), clusterability rises with $\tau$ and falls as $q$ grows
(\zref{Table}{tab:syn_infonce}; P10).

\begin{table*}[t]
\centering
\small
\setlength{\tabcolsep}{4pt}
\begin{adjustbox}{max width=\textwidth}
\begin{tabular}{lccccc}
\toprule
Batch & $q$ & $\tau$ = 0.1 & 0.2 & 0.5 & 1.0 \\
\midrule
random & 0.010 & 1.52 & 3.89 & 38.8 & 39.0 \\
$P$ = 64 & 0.012 & 1.34 & 2.92 & 32.7 & 34.1 \\
$P$ = 16 & 0.059 & 0.71 & 0.63 & 3.29 & 9.11 \\
$P$ = 4 & 0.247 & 0.45 & 0.12 & 0.10 & 0.19 \\
\bottomrule
\end{tabular}
\end{adjustbox}
\caption{Synthetic InfoNCE ($\omega$ = 0.3, $K$ = 100, $d$ = 32): clusterability $C$ by batch composition and
temperature. $q$: measured same-unit fraction of the negatives.}
\label{tab:syn_infonce}
\end{table*}

\textbf{The share needs the expectation.} Replacing the expectations in \zeqref{Eq.}{eq:share} by
$e^{\mathbb{E}[s]/\tau}$ predicts the measured synthetic share at $\tau$ = 0.5 and 1.0 (0.068 against 0.065, 0.027
against 0.026) but overestimates it at $\tau$ = 0.1 (0.91 against 0.75). The spike data show the same bias (0.73
against 0.50): at low temperature the spread of the similarities matters.

\textbf{Intervention: units per batch.} Fixing the number of units per batch with PK sampling reproduces the
synthetic trend on spikes (\zref{Table}{tab:pk}; P3). SimCLR at $\tau$ = 0.2 goes from 32.0 units with random batches
(about 91 units per batch) to 29.5, 4.5 and 0 at $P$ = 64, 32 and 8.

\begin{table}[t]
\centering
\small
\setlength{\tabcolsep}{3pt}
\begin{adjustbox}{max width=\columnwidth}
\begin{tabular}{lcccc}
\toprule
Objective & $P$ = 8 & 32 & 64 & random ($\approx$ 91) \\
\midrule
SimCLR, $\tau$ = 0.1 & 0.0 & 1.0 & 1.5 & 2.6 \\
SimCLR, $\tau$ = 0.2 & 0.0 & 4.5 & 29.5 & 32.0 \\
VICReg (projector, 512-d) & 0.0 & 31.5 & 41.5 & 43.4 \\
VICReg on $h$ (128-d) & 6.0 & 23.5 & 28.5 & 27.7 \\
\bottomrule
\end{tabular}
\end{adjustbox}
\caption{Spike level: units recovered by HDBSCAN with $K$ unknown (of 100) by the number of units per batch $P$
(PK sampling; 2 seeds).}
\label{tab:pk}
\end{table}

\textbf{VICReg depends on batch composition.} The prediction that VICReg is insensitive to batch composition (P3$'$)
fails: with a projector it recovers no unit at $P$ = 8 and 31.5 at $P$ = 32, against 43.4 with random batches
(\zref{Table}{tab:pk}). The synthetic level shows the same effect (\zref{Table}{tab:syn_vicreg}): VICReg acting on the
embedding loosens the units once $d$ is several times larger than $P$. This is the dimension filling of
\zref{Lemma}{lem:fill} (P8). In practice the loss appears only once $d$ exceeds $K_b$ by a factor of about 4--8,
because density clustering tolerates a moderate drop of $C$. Removing the projector does not remove the effect;
the smaller dimension of $h$ (128 against 512) only makes it less sensitive at $P$ = 8 (6.0 against 0.0 units).

\begin{table*}[t]
\centering
\small
\setlength{\tabcolsep}{2.5pt}
\begin{adjustbox}{max width=\textwidth}
\begin{tabular}{lcccccc}
\toprule
$P$ & $d$ = 8 & 16 & 32 & 64 & 128 & 256 \\
\midrule
8 & 26/1.6 & 91/2.5 & 99/1.8 & 77/0.96 & 1/0.50 & 0/0.28 \\
32 & 55/3.0 & 100/5.0 & 100/6.4 & 100/6.4 & 100/4.5 & 100/1.9 \\
random & 73/3.6 & 100/6.3 & 100/8.9 & 100/10.6 & 100/9.7 & 100/5.8 \\
\bottomrule
\end{tabular}
\end{adjustbox}
\caption{Synthetic VICReg on the embedding itself ($K$ = 100): HDBSCAN units / $C_{\mathrm{med}}$ by units per batch
$P$ and dimension $d$.}
\label{tab:syn_vicreg}
\end{table*}

\textbf{SIGReg: two opposite effects of dimension.} For a fixed mixture with total covariance $I$, the SIGReg
statistic falls steeply with $d$ and is not monotone in $K$: it is largest near $K - 1 \approx d$
(\zref{Table}{tab:syn_sigreg}), as \zref{Proposition}{prop:sigreg}(b) states. When the embedding is optimised under
invariance plus $\lambda$\,SIGReg, however, dimension filling dominates once $d \gg K$: at $K$ = 10 and $\lambda$ =
0.05, $C$ falls from 0.35 to 0.15 to 0.07 for $d$ = 16, 64 and 256. At $K$ = 100 and $\lambda$ = 0.01 the first
effect dominates for $d < K$: 16 units at $d$ = 16, against 100 at $d$ = 64 and 256. The prediction that a higher
$d$ reduces the harm (P6) is therefore replaced by the two-regime statement of \zref{Proposition}{prop:sigreg}. On
spikes, with about 91 units per batch, the 16-dimensional projector is hurt most at $\lambda$ = 0.2 (1.0 unit),
whereas 64 and 256 dimensions are equal (7.0 and 6.5; \zref{Table}{tab:lam_dz}); all widths collapse between
$\lambda$ = 0.05 and 0.2.

\begin{table}[t]
\centering
\small
\setlength{\tabcolsep}{4pt}
\begin{adjustbox}{max width=\columnwidth}
\begin{tabular}{lccc}
\toprule
$K$ & $d$ = 16 & 64 & 256 \\
\midrule
10 & 58.5 & 1.6 & 1.0 \\
30 & 138.7 & 9.2 & 1.2 \\
100 & 43.1 & 42.4 & 2.3 \\
\bottomrule
\end{tabular}
\end{adjustbox}
\caption{SIGReg statistic of fixed mixtures with total covariance $I$ and between-unit share $\rho$ = 0.9 inside the
span of the means (Gaussian baseline $\approx$ 1).}
\label{tab:syn_sigreg}
\end{table}

\begin{table}[t]
\centering
\small
\setlength{\tabcolsep}{4pt}
\begin{adjustbox}{max width=\columnwidth}
\begin{tabular}{lcccc}
\toprule
$\lambda$ & $d_z$ = 16 & 64 & 256 & on $h$ (128-d) \\
\midrule
0.05 & 37.0 & 36.0 & 33.0 & 18.0 \\
0.2 & 1.0 & 7.0 & 6.5 & 0.0 \\
0.5 & 0.0 & 0.0 & 0.0 & 0.0 \\
\bottomrule
\end{tabular}
\end{adjustbox}
\caption{Spike level, SIGReg: units recovered by HDBSCAN with $K$ unknown by SIGReg weight $\lambda$ and projector
width $d_z$, or with SIGReg on $h$ (no projector).}
\label{tab:lam_dz}
\end{table}

\textbf{Prototype objectives.} At the synthetic level, with $M$ prototypes and $K$ = 100 units, $M < K$ merges
units (6.3 units per prototype at $M$ = 16, no unit recovered), and $M \geq 2.5K$ recovers all units when unit sizes
are equal. With Zipf-distributed sizes more prototypes than units are used (104 at $M$ = 256, 115 at $M$ = 1,024):
large units are split, and fewer units are recovered (89 and 96 against 100).

On spikes we trained DINO on three caches of the simulated recording, always for 3,660 steps
(\zref{Table}{tab:dino}): at most 500 spikes per unit (near balanced; 39,351 spikes, about 30 passes), all spikes
(firing rates 0.1--8.2~Hz; 265,886 spikes, about 4.4 passes), and a random subsample of all spikes to the size of the
first, which keeps the imbalance but matches the number of spikes and of passes. With all spikes and many prototypes,
the units recovered fall (37.5 to 29.0 at $M$ = 256, 36.5 to 21.0 at $M$ = 1,024) and the prototypes in use collapse
to about 10, a partial prototype collapse \citep{govindarajan2024,arteaga2026}; the units with the highest firing
rates lose most (accuracy 0.62 to 0.38 at $M$ = 1,024). The subsample, however, recovers 32.5 and 36.0 units with
28.5 and 46.0 prototypes in use, close to the near-balanced cache (37.5 and 36.5 units, 29.5 and 45.5 prototypes).
Firing-rate imbalance alone therefore neither collapses the prototypes nor splits large units on spikes (P9 not
supported); the collapse comes with more spikes for the same number of steps. In the main-table models, the units
with the lowest firing rates are poorly recovered by every objective (accuracy 0.14--0.18), which reflects their few
spikes.

\begin{table}[t]
\centering
\small
\setlength{\tabcolsep}{3pt}
\begin{adjustbox}{max width=\columnwidth}
\begin{tabular}{lcccc}
\toprule
Training data & $M$ = 16 & 64 & 256 & 1,024 \\
\midrule
near balanced ($\leq$ 500 per unit) & 29.5/10.5 & 33.5/21.5 & 37.5/29.5 & 36.5/45.5 \\
imbalanced, same size (control) & 31.0/10.5 & 34.0/22.5 & 32.5/28.5 & 36.0/46.0 \\
all spikes (imbalanced, 6.8$\times$ larger) & 32.5/11.0 & 34.0/15.0 & 29.0/11.0 & 21.0/9.5 \\
\bottomrule
\end{tabular}
\end{adjustbox}
\caption{Spike level, DINO: units recovered by HDBSCAN with $K$ unknown / prototypes in use, by number of prototypes
$M$; 3,660 steps and 2 seeds each. The control is a random subsample of all spikes to the size of the near-balanced
cache.}
\label{tab:dino}
\end{table}

\begin{table*}[t]
\centering
\small
\setlength{\tabcolsep}{2.5pt}
\begin{adjustbox}{max width=\textwidth}
\begin{tabular}{p{0.55\textwidth}lp{0.25\textwidth}}
\toprule
Prediction & From & Outcome \\
\midrule
P1 same-unit share falls, clusterability rises with $\tau$ & \zref{Prop.}{prop:infonce} & holds \\
P2 removing same-unit negatives repairs it & \zref{Prop.}{prop:infonce} & holds \\
P3 fewer units per batch hurt contrastive learning & \zref{Prop.}{prop:infonce} & holds \\
P3$'$ VICReg insensitive to batch composition & original form & \textbf{fails}: \zref{Lemma}{lem:fill} \\
P4 SIGReg harms above a threshold in $\lambda$ & \zref{Prop.}{prop:sigreg} & holds \\
P5 the threshold is lower for fewer units & \zref{Prop.}{prop:sigreg} & holds \\
P6 higher $d$ reduces the SIGReg harm & original form & \textbf{fails}: two regimes \\
P7 SIGReg on $h$ hurts more than on $z$ & \zref{Prop.}{prop:sigreg} & holds \\
P8 second moments loosen units when $d \gg K_b$ & \zref{Lemma}{lem:fill} & holds (above 4--8$\times$) \\
P9 prototypes fail under unequal firing rates & \zref{Prop.}{prop:dino} & \textbf{not supported} on spikes: control \\
P10 graph connectivity is necessary & \zref{Prop.}{prop:infonce} & holds (also \zref{Table}{tab:aug_abl}[b]) \\
\midrule
N1 no noise augmentation $\Rightarrow$ more fragile to added noise & \zref{Sec.}{sec:nuisance} & \textbf{fails}: acts
through the objective \\
N2 drift robustness ends at the augmentation range & \zref{Sec.}{sec:nuisance} & \textbf{fails}: coordinates decide \\
\bottomrule
\end{tabular}
\end{adjustbox}
\caption{Predictions and outcomes. P3$'$ and P6 were the original predictions; the propositions in
\zref{Section}{sec:analysis} are stated in their revised form. N1 and N2 are the hypotheses of the noise and drift
experiments.}
\label{tab:predictions}
\end{table*}

\zref{Table}{tab:predictions} lists all predictions. Besides the two that led to revised propositions, two hypotheses
about the augmentations failed: removing the noise augmentation does not make an encoder more fragile to added noise
(\zref{Table}{tab:n1}), and drift robustness does not end at the range of the drift augmentation (\zref{Table}{tab:n2}).

\subsection{Noise and drift at test time}

\begin{table}[t]
\centering
\small
\setlength{\tabcolsep}{2.5pt}
\begin{adjustbox}{max width=\columnwidth}
\begin{tabular}{lcccccc}
\toprule
 & \multicolumn{4}{c}{HDB, noise $\times\alpha$} & \multicolumn{2}{c}{+loc} \\
\cmidrule(lr){2-5}\cmidrule(lr){6-7}
Encoder & 0.5 & 1 & 1.5 & 2 & 1 & 2 \\
\midrule
VICReg-LV & \textbf{61.3} & \textbf{52.3} & \textbf{46.3} & \textbf{24.3} & 70.3 & \textbf{64.0} \\
VICReg & 51.0 & 43.3 & 31.3 & 14.7 & 70.7 & 62.3 \\
\quad no noise aug. & 49.5 & 42.0 & 30.5 & 11.5 & 70.0 & 61.0 \\
SIGReg & 51.3 & 35.7 & 18.3 & 4.0 & 70.0 & 58.7 \\
\quad no noise aug. & 41.5 & 17.0 & 6.5 & 4.5 & 63.0 & 51.0 \\
SimCLR, $\tau$ = 0.5 & 54.3 & 33.7 & 22.0 & 12.0 & 71.0 & 60.3 \\
SimCLR, $\tau$ = 0.1 & 20.0 & 2.0 & 1.3 & 0.7 & 58.7 & 26.3 \\
DINO & 50.0 & 36.3 & 22.0 & 9.0 & 70.0 & 58.7 \\
PCA & 9.0 & 8.0 & 6.0 & 4.0 & 8.0 & 4.0 \\
\bottomrule
\end{tabular}
\end{adjustbox}
\caption{Noise at test time (N1). The evaluation recording is re-generated with the same units and spikes and the
noise level scaled by $\alpha$; trained encoders are applied unchanged. Units recovered with $K$ unknown (of 74
units with $\geq$ 20 of the 20,000 spikes detected at every $\alpha$; means over 2--3 seeds).}
\label{tab:n1}
\end{table}

\begin{table}[t]
\centering
\small
\setlength{\tabcolsep}{2.5pt}
\begin{adjustbox}{max width=\columnwidth}
\begin{tabular}{lcccccc}
\toprule
 & \multicolumn{4}{c}{HDB, drift $\pm A$ ($\mu$m)} & \multicolumn{2}{c}{+loc, $A$ = 60} \\
\cmidrule(lr){2-5}\cmidrule(lr){6-7}
Encoder & 0 & 20 & 40 & 60 & est. & true \\
\midrule
VICReg-LV & \textbf{56.7} & \textbf{52.7} & \textbf{49.3} & \textbf{46.7} & 72.0 & 74.0 \\
VICReg & 47.7 & 45.3 & 42.0 & 39.0 & 71.7 & 75.0 \\
\quad no drift aug. & 53.0 & 45.0 & 41.0 & 38.5 & \textbf{72.5} & \textbf{75.5} \\
\quad no coordinates & 30.7 & 24.0 & 21.0 & 19.7 & 56.7 & 63.7 \\
SIGReg & 40.7 & 34.7 & 31.0 & 29.0 & 70.3 & 73.3 \\
SimCLR, $\tau$ = 0.5 & 45.3 & 33.0 & 29.0 & 26.7 & 71.3 & 75.0 \\
DINO & 44.3 & 35.7 & 29.3 & 27.7 & 69.0 & 74.7 \\
PCA & 58.0 & 7.0 & 0.0 & 0.0 & 0.0 & 0.0 \\
\bottomrule
\end{tabular}
\end{adjustbox}
\caption{Drift at test time (N2). The evaluation recording is re-generated with the same units and spikes and a
zig-zag displacement between $+A$ and $-A$ (the training recording has $A$ = 20); trained encoders are applied
unchanged. Units recovered with $K$ unknown (of 84), on $h$ alone and with the location block registered by the
estimated or by the true displacement. Means over 2--3 seeds.}
\label{tab:n2}
\end{table}

Background noise is taken from the same recording at times without a nearby spike, and a collision adds a spike of
another unit; both link views of a unit recorded under different noise and overlap. How much an objective depends
on them differs widely (\zref{Table}{tab:aug_wave}): removing the noise or the collision augmentation costs VICReg 1.9
and 0.4 units but SIGReg 19.5 and 22.5. This agrees with \zref{Proposition}{prop:sigreg}: SIGReg pulls the whole
embedding towards an isotropic Gaussian, and the augmentations are what supplies the within-unit directions that
the invariance term then compresses; VICReg only bounds the variance from below. The ranking of objectives
therefore depends on the augmentations.

\textbf{Robustness to noisier recordings.} We re-generated the evaluation recording with the same units, templates
and spike times and the noise level scaled by $\alpha$ = 0.5--2, and applied the trained encoders unchanged,
always to the same 20,000 spikes (\zref{Table}{tab:n1}). Every encoder degrades monotonically with $\alpha$ and
improves at lower noise, but at very different rates: from $\alpha$ = 1 to 2, VICReg-LV keeps 46\% of its units,
VICReg 34\%, SimCLR at $\tau$ = 0.5 36\%, DINO 25\% and SIGReg 11\%, ending at the level of PCA. The linear probe
of VICReg falls only from 0.963 to 0.905 meanwhile: noise, too, erodes clusterability long before decodability.
Training without the noise augmentation does \emph{not} make an encoder more fragile to added noise: VICReg without
it follows VICReg at every $\alpha$, and SIGReg without it is worse at every $\alpha$, including $\alpha$ = 0.5,
where the test recording is cleaner than the training one. The noise augmentation therefore acts through the
objective, by shaping the units during training, rather than by buying robustness to noise at test time; it
needs only noise snippets of the recording itself, not the clean targets that a denoiser needs \citep{zhang2025}. The
location block buffers most of the loss (VICReg-LV keeps 64.0 of 70.3 units), except for SimCLR at $\tau$ = 0.1.

\textbf{Larger drift.} We re-generated the evaluation recording with zig-zag displacements of $\pm$0--60~$\mu$m,
beyond the drift augmentation of VICReg-LV (15~$\mu$m) and of the other encoders (40~$\mu$m;
\zref{Table}{tab:n2}). PCA in absolute channel space, the classical feature, recovers 58 units without drift and none
from $\pm$40~$\mu$m. Learned embeddings degrade gradually, without a break at the range of their drift augmentation:
VICReg-LV loses 3.4 units from $\pm$20 to $\pm$40~$\mu$m and VICReg 3.3, although only VICReg was trained with
drifts that large. Removing the drift augmentation helps without drift (53.0 against 47.7 units) and costs
nothing at $\pm$60~$\mu$m. Most of the robustness therefore comes from the neuron-centred coordinates, which move
with the neuron, rather than from the drift augmentation, whose role is to link the views of a spike
(\zref{Table}{tab:aug_abl}[b]). Encoders without coordinate input lose a larger share (36\% against 18\% for VICReg
from 0 to $\pm$60~$\mu$m). At large drift the bottleneck moves to the location block: at $\pm$60~$\mu$m the estimated
displacement errs by more than 19~$\mu$m for 10\% of the spikes, and registering with the true displacement restores
75.0 units for VICReg (71.7 with the estimate) and 74.7 for DINO (69.0). Drift correction for the location, not
for the embedding, is what large motion requires. Rigid shifts of the probe between sessions likewise change the
units recovered by at most 2--3 (\zref{Section}{sec:chronic}).

\FloatBarrier

\FloatBarrier
\section{Additional Scaling Diagnostics}
\label{app:moco}
\label{app:deploy}
\label{app:practice}

\begin{figure}[h!]
\centering
\includegraphics[width=0.55\linewidth]{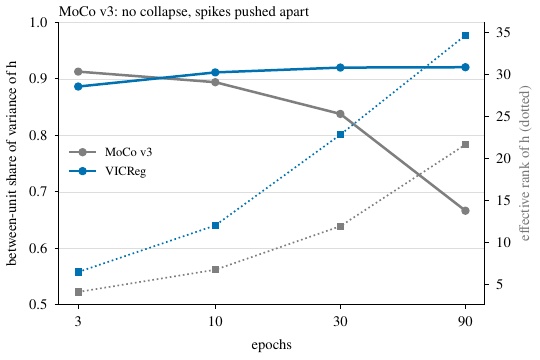}
\caption{\textbf{MoCo v3 does not collapse.} Effective rank of $h$ (dotted, right axis) and share of the variance
of $h$ that lies between units (solid, left axis) after 3, 10, 30 and 90 epochs: the rank rises as for VICReg, but
the between-unit share falls from 0.91 to 0.67.}
\label{fig:moco}
\end{figure}

\textbf{MoCo v3 gets worse with training.} MoCo v3 is the only method that degrades (27.3 units at 10 epochs, 2.7
at 90). This is not dimensional collapse: the effective rank of $h$ rises from 4.2 to 21.6
(\zref{Figure}{fig:moco}). Instead, the share of variance between units falls from 0.91 to 0.67 and the mean
cosine similarity within a unit from 0.987 to 0.908, whereas VICReg keeps both (0.89--0.92 and 0.97): the
contrastive loss keeps pushing spikes of the same unit apart, as \zref{Proposition}{prop:infonce} predicts.

\FloatBarrier
\section{Additional experiments}
\label{app:extra}

\subsection{Clustering beyond HDBSCAN}
\label{app:clustering}

\begin{table*}[t]
\centering
\small
\setlength{\tabcolsep}{3.5pt}
\begin{adjustbox}{max width=\textwidth}
\begin{tabular}{lcccccc}
\toprule
 & \multicolumn{2}{c}{k-means, $K$ given} & \multicolumn{2}{c}{HDBSCAN, $K$ unknown} & \multicolumn{2}{c}{Geometry of units} \\
\cmidrule(lr){2-3}\cmidrule(lr){4-5}\cmidrule(lr){6-7}
Objective & PCA-10 & all 128 & default & best of 18 & within share & spread CV \\
\midrule
SimCLR, $\tau$ = 0.1 & 25.6 & 51.4 & 2.6 & 15.6 & 0.31 & 0.42 \\
\quad \textcolor{gray}{without same-unit negatives$^{\ddagger}$} & \textcolor{gray}{59.3} & \textcolor{gray}{64.3} & \textcolor{gray}{41.3} & \textcolor{gray}{52.3} & \textcolor{gray}{0.10} & \textcolor{gray}{1.03} \\
SimCLR, $\tau$ = 0.5 & 50.3 & 60.0 & 32.3 & 46.3 & 0.06 & 1.28 \\
MoCo v3 & 44.2 & 60.0 & 20.6 & 41.4 & 0.23 & 0.60 \\
DINO & 51.6 & 54.8 & 33.0 & 47.0 & 0.11 & 1.04 \\
SIGReg & 52.0 & 58.2 & 36.0 & 42.8 & 0.08 & 1.05 \\
\quad with larger local views & \textbf{59.0} & 61.7 & 48.0 & 52.3 & 0.07 & 1.19 \\
VICReg & 48.8 & 57.4 & 43.4 & 49.4 & 0.05 & 1.43 \\
VICReg-LV (ours) & 58.8 & \textbf{62.2} & \textbf{52.8} & \textbf{55.2} & 0.05 & 1.40 \\
\bottomrule
\end{tabular}
\end{adjustbox}
\caption{The same embeddings $h$ (simulation, 100 units) under k-means given the true $K$ and HDBSCAN with $K$
unknown: units recovered with accuracy $\geq$ 0.8. k-means is run on the standardised first 10 principal components
(as HDBSCAN) or on all 128 standardised dimensions; HDBSCAN at its default setting and at the best of 18 settings
chosen with labels. Within share: within-unit variance over total variance; spread CV: coefficient of variation of
the within-unit variance across units (both on the 10 components, with labels). Means over 3--5 seeds.
$^{\ddagger}$Same-unit negatives removed with labels (oracle); excluded from the best values.}
\label{tab:cluster}
\end{table*}

\textbf{Clusterings with and without $K$ ask for different representations.} SimCLR at $\tau$ = 0.1 recovers 48.8
units under a mixture given $K$ and 2.6 under HDBSCAN (\zref{Table}{tab:main}), and among the seven objectives of
\zref{Table}{tab:cluster}, VICReg is second under HDBSCAN (43.4) but fifth under k-means given $K$ (48.8, behind SIGReg,
DINO and SimCLR at $\tau$ = 0.5). Which representation is best depends on the clustering it is paired with.
Our representation is among the best for k-means too (58.8 units), with SIGReg-LV (59.0); SimCLR at
$\tau$ = 0.1 is the worst (25.6). The rankings under k-means, the mixture and HDBSCAN differ (MoCo v3: 60.0 units
with k-means on all dimensions, 20.6 with HDBSCAN), and so does the geometry of the units: tight for VICReg
(within-unit share 0.05), loose but even for MoCo v3 (0.23, spread CV 0.60). VICReg's units are tight but unequal
in spread (CV 1.43), and k-means recovers fewer of them than the mixture (48.8 against 59.2); without the projector
the spreads are most unequal (CV 1.90) and k-means recovers fewest (27.0).

\textbf{Shaping the distribution helps k-means and hurts density clustering.} SIGReg, whose regulariser shapes the
distribution, has looser but more even units than VICReg, which only fixes its scale (within-unit share 0.08 against
0.05, spread CV 1.05 against 1.43; \zref{Table}{tab:cluster}). It recovers more units with k-means (52.0 against 48.8)
and fewer with HDBSCAN (36.0 against 43.4), and with the larger local views it ties under k-means (59.0 against 58.8)
and still loses under HDBSCAN (48.0 against 52.8). Its density gaps are shallower: midway between neighbouring units
the density, relative to that at their centres, is about ten times higher than for VICReg, and about thirty times
higher with the larger local views. With nine times longer training, the gaps become as deep as VICReg's and SIGReg
catches up (\zref{Table}{tab:gap}; \zref{Appendix}{app:sigreg}): the difference lies in how fast the gaps form.

\begin{table*}[t]
\centering
\small
\setlength{\tabcolsep}{3pt}
\begin{adjustbox}{max width=\textwidth}
\begin{tabular}{lcccccccc}
\toprule
 & \multicolumn{4}{c}{HDBSCAN on $h$} & \multicolumn{4}{c}{HDBSCAN on $h$ + location} \\
\cmidrule(lr){2-5}\cmidrule(lr){6-9}
Objective & PCA-10 & PCA-20 & PCA-32 & all 128 & PCA-10 & PCA-20 & PCA-32 & all 128 \\
\midrule
SimCLR, $\tau$ = 0.1 & 2.0 & 0.7 & 2.7 & 3.7 & 58.3 & 15.0 & 33.0 & 55.7 \\
SimCLR, $\tau$ = 0.5 & 33.0 & 30.7 & 34.7 & 38.0 & 77.0 & 77.3 & 76.3 & 76.3 \\
MoCo v3 & 20.0 & 21.7 & 22.0 & 33.7 & 66.0 & 66.7 & 63.7 & 68.7 \\
DINO & 32.0 & 34.7 & 31.0 & 40.3 & 75.7 & 73.3 & 71.7 & 72.3 \\
SIGReg & 35.7 & 33.7 & 31.7 & 37.0 & 76.3 & 74.0 & 73.3 & 73.0 \\
VICReg & 43.3 & 40.7 & 41.3 & 43.3 & 77.7 & 77.3 & 77.0 & 76.3 \\
VICReg-LV (ours) & \textbf{53.0} & \textbf{52.3} & \textbf{52.0} & \textbf{51.3} & 76.3 & 77.0 & 76.3 & 73.3 \\
\bottomrule
\end{tabular}
\end{adjustbox}
\caption{Dimension before clustering (simulation, 100 units): units recovered by HDBSCAN at its default setting on
the standardised first $n$ principal components of $h$ or on all 128 standardised dimensions, alone and with the
location block at 5~$\mu$m. Means over 3 seeds.}
\label{tab:dims}
\end{table*}

\textbf{No clustering recovers all separable units.} No clustering of our $h$ recovers more than about 62 of 100
units, against 72.0 for a supervised encoder of the same size (\zref{Appendix}{app:extra}). HDBSCAN also depends on
settings that can only be chosen with labels: the best of 18 settings adds up to 21 units on the simulation
(\zref{Table}{tab:cluster}) and, for zero-shot encoders on IBL, 35.3 instead of 7.7; the number of principal
components changes the result by up to 14 units for MoCo v3 but barely for ours (\zref{Table}{tab:dims}).

A clustering stage designed for sorting, one that needs neither $K$ nor a tuned setting and can follow units over
time (\zref{Section}{sec:realtime}), is therefore the main open component; we leave it to future work.

\subsection{Component ablations}
\label{app:ablation}

\begin{table}[t]
\centering
\small
\setlength{\tabcolsep}{4pt}
\begin{adjustbox}{max width=\columnwidth}
\begin{tabular}{llcc}
\toprule
\multicolumn{4}{l}{\emph{(a) Coordinate input}} \\
 & & with & without \\
\midrule
Simulation (VICReg) & HDB & \textbf{43.4} & 22.7 \\
 & +loc & \textbf{77.0} & 57.0 \\
IBL (VICReg-LV) & HDB & \textbf{50.7} & 10.3 \\
 & +loc & \textbf{127.3} & 47.7 \\
\bottomrule
\end{tabular}
\end{adjustbox}

\vspace{6pt}
\setlength{\tabcolsep}{3pt}
\begin{tabular}{lrrrr}
\toprule
\multicolumn{5}{l}{\emph{(b) Position augmentation (simulation)}} \\
 & \multicolumn{2}{c}{VICReg} & \multicolumn{2}{c}{SIGReg} \\
\cmidrule(lr){2-3}\cmidrule(lr){4-5}
Augmentations & units & $\Delta$ & units & $\Delta$ \\
\midrule
All & 43.4 & & 36.0 & \\
\quad without drift & 45.5 & $+$2.1 & 38.0 & $+$2.0 \\
\quad without origin jitter & 45.5 & $+$2.1 & 40.0 & $+$4.0 \\
\quad without both & 0.0 & \textbf{$-$43.4} & 0.0 & \textbf{$-$36.0} \\
\quad CEED's set (no position) & 0.0 & \textbf{$-$43.4} & 0.0 & \textbf{$-$36.0} \\
\midrule
No coordinates, all & 22.7 & & 13.3 & \\
\quad without both & 24.3 & $+$1.6 & 19.3 & $+$6.0 \\
\bottomrule
\end{tabular}
\caption{(a) Units recovered with and without channel-coordinate input, by HDBSCAN with $K$ unknown on $h$ alone
(HDB) and with the location block (+loc). (b) Position-augmentation ablations: units recovered (HDB) and change
$\Delta$ from all augmentations; bold: loss of more than 10 units. With coordinates, removing both position
augmentations collapses every objective, while either one suffices; without coordinates nothing collapses. Means
over 2--5 seeds.}
\label{tab:aug_abl}
\end{table}

\begin{table}[t]
\centering
\small
\setlength{\tabcolsep}{4pt}
\begin{adjustbox}{max width=\columnwidth}
\begin{tabular}{lcc}
\toprule
Features clustered & Simulation & IBL \\
\midrule
Location alone & 34 & 1 \\
Embedding alone & 43.3 & 50.7 \\
Embedding + location & \textbf{77.7} & \textbf{127.3} \\
\quad location weight set with labels & 76.7 & 127.7 \\
Embedding without coordinates + location & 65.0 & 47.7 \\
\bottomrule
\end{tabular}
\end{adjustbox}
\caption{Location and the learned embedding are complementary. Units recovered by HDBSCAN with $K$ unknown
(accuracy $\geq$ 0.8) on the simulation (VICReg; 100 units) and IBL (VICReg-LV; 400 units). Location is the centre of
mass (drift-registered on the simulation), appended at the fixed scale $s_L$ = 5~$\mu$m; the oracle row sets the two
block scales from the labels. Means over 3 seeds.}
\label{tab:loc}
\end{table}

\begin{table*}[t]
\centering
\small
\setlength{\tabcolsep}{3pt}
\begin{adjustbox}{max width=\textwidth}
\begin{tabular}{lcccccc}
\toprule
 & \multicolumn{3}{c}{VICReg} & \multicolumn{3}{c}{SIGReg} \\
\cmidrule(lr){2-4}\cmidrule(lr){5-7}
Invariance / regulariser & HDB & +loc & probe & HDB & +loc & probe \\
\midrule
$z$ / $z$ (default) & \textbf{43.4} & \textbf{77.7} & \textbf{0.963} & \textbf{36.0} & \textbf{76.3} & \textbf{0.957} \\
$h$ / $h$ (no projector) & 27.7 & 73.0 & 0.946 & 18.0 & 74.0 & 0.920 \\
$z$ / $h$ & 0.0 & 0.3 & 0.330 & 0.0 & 0.0 & 0.282 \\
$h$ / $z$ & 0.0 & 0.0 & 0.380 & 0.0 & 5.0 & 0.774 \\
\bottomrule
\end{tabular}
\end{adjustbox}
\caption{Where the loss acts (simulation, means over 3 seeds; 5 for HDB of the default). Splitting the two terms
across $h$ and $z$ collapses the representation, and applying both to $h$ loses about half of the units recovered
with $K$ unknown.}
\label{tab:hz}
\end{table*}

\textbf{Coordinates help, but only with position augmentation.} A spike is recorded on many channels, and how its
amplitude falls off across them depends on where the neuron lies relative to the probe. Coordinates tell the encoder
where each channel lies relative to the neuron, so it can use this spatial footprint and not only the waveform of
each channel. With position augmentation, coordinate input raises the units recovered with $K$ unknown from 22.7 to
43.4 on simulation, and for VICReg-LV from 10.3 to 50.7 on IBL (\zref{Table}{tab:aug_abl}[a]).

\textbf{Without position augmentation the graph falls apart.} Without drift and origin jitter, the two views of a
spike share exact coordinates, so the encoder can identify each spike by them instead of by its waveform. Removing
both position augmentations, or using CEED's augmentations, collapses all four objectives to 0 units
(\zref{Table}{tab:aug_abl}[b]), and even the linear probe falls to 0.17--0.59 (\zref{Section}{sec:nuisance} explains
why). Either position augmentation alone suffices, and without
coordinate input the encoder does not collapse (24.3 units): the coordinates are what creates the shortcut. Larger local views add a
further 9.4 units on simulation and double the units on IBL (24.7 to 50.7; \zref{Table}{tab:main}).

\FloatBarrier
\subsection{Further experiments}

\textbf{Joint training and transfer.} Each step takes one batch of labelled simulated spikes and one batch of
unlabelled IBL training spikes; the loss is $L_\mathrm{sup} + L_\mathrm{VICReg}$, with the views of VICReg-LV, for 8
epochs of the simulated data. ArcFace ($s$ = 30, $m$ = 0.2) acts either on $h$ or on a 512-dimensional projector
output; SupCon uses batches of 64 units $\times$ 4 spikes. Zero-shot models are trained on the simulations alone and
evaluated on IBL without adaptation.

\textbf{Projector placement.} \zref{Table}{tab:hz} moves the invariance and the regulariser of VICReg and SIGReg
between $h$ and $z$. Removing the projector also removes its parameters, and the final LayerNorm of the encoder may
hinder SIGReg on $h$ \citep{maes2026}, so the $h$/$h$ row may underestimate what losses on $h$ can reach.

\textbf{Scaling.} Data and model scaling keep the number of training steps fixed: a fraction $f$ of every unit's
training spikes of the evaluation recording, or the first $n$ of the eight training recordings (units never seen
at evaluation). Encoder widths are $d$ = 64, 128, 256 with feed-forward $2d$; the epoch budgets 10, 30 and 90 each
use their own cosine schedule.

\textbf{Established sorters.} Given the 20,000 ground-truth spike times, the feature and clustering stages of
SpyKING CIRCUS 2 (SpikeInterface 0.105), MountainSort 5 (0.5.10) and HerdingSpikes 2 (0.4.6) run with default
parameters, with detection replaced by the given times and without template matching; HerdingSpikes 2 is also run
with the drift-registered centre of mass. Kilosort 4 (4.1.7) detects the spikes itself and is run with default
parameters on the full recording.

\textbf{Published representations.} CEED is retrained with the authors' code and the settings of its released IBL
model (MLP encoder, 11 channels, 5 output dimensions, the authors' augmentation probabilities, Adam, learning rate
$10^{-3}$, batch 256, 400 epochs). HuiduRep is trained from scratch with the released architecture (4 layers) and
the optimisation of its training notebook (AdamW, learning rate $4\times10^{-4}$, weight decay $10^{-4}$, batch
1,024, 32 epochs, 4 warm-up epochs, cosine schedule). Both receive our simulation exported to the CEED format (21
channels, 121 samples). SimSort's released identifier is applied zero-shot to 4 channels around the peak and
samples 20--69, after its per-batch rank-8 SVD reconstruction over batches of 256 spikes that mix units, as in its
pipeline; on the simulation we also report inputs rescaled to the median peak amplitude of IBL.

\begin{table}[h!]
\centering
\small
\setlength{\tabcolsep}{3pt}
\begin{adjustbox}{max width=\columnwidth}
\begin{tabular}{lcccc}
\toprule
Sorter & Units & Acc. & Prec. & Rec. \\
\midrule
SpyKING CIRCUS 2 & 53 & 0.72 & 0.87 & 0.74 \\
MountainSort 5 & 31 & 0.64 & 0.79 & 0.70 \\
HerdingSpikes 2 & 3 & 0.36 & 0.88 & 0.39 \\
\quad + registered location & 13 & 0.55 & 0.88 & 0.58 \\
Kilosort 4, given times & 15 & 0.26 & 0.28 & 0.41 \\
Kilosort 4, own detection & 29 & 0.56 & -- & -- \\
\midrule
VICReg-LV & 52.8 & 0.61 & 0.64 & 0.66 \\
VICReg-LV + location (ours) & \textbf{76.8} & \textbf{0.85} & \textbf{0.89} & \textbf{0.87} \\
\bottomrule
\end{tabular}
\end{adjustbox}
\caption{Established sorters on the simulation, given the same 20,000 spike times (feature and clustering stages,
default settings, no template matching; Kilosort 4 with its stages patched to accept given times). Units: accuracy
$\geq$ 0.8; Acc., Prec., Rec.: means over the 100 units (SpikeForest definitions; \citealt{magland2020});
HerdingSpikes 2 also with our drift-registered location. Kilosort 4 with its own detection is scored on the evaluation
spikes it detected. VICReg-LV: means over 5 seeds.}
\label{tab:sorters_full}
\end{table}

\textbf{Precision and recall of established sorters.} \zref{Table}{tab:sorters_full} details \zref{Table}{tab:sorters}.
The sorters are precise but miss many spikes: HerdingSpikes 2 splits most units (recall 0.39), and Kilosort 4 merges
them when its stages are run on given times (precision 0.28). Our method has both the highest precision and the
highest recall.

\begin{table}[h!]
\centering
\small
\setlength{\tabcolsep}{3pt}
\begin{adjustbox}{max width=\columnwidth}
\begin{tabular}{rcccc}
\toprule
 & \multicolumn{2}{c}{GMM, $K$ given (ARI)} & \multicolumn{2}{c}{HDBSCAN (recovered)} \\
\cmidrule(lr){2-3}\cmidrule(lr){4-5}
Units & CEED & VICReg-LV & CEED & VICReg-LV \\
\midrule
10 & 0.646 & 0.747 & 21\% & 43\% \\
20 & 0.526 & 0.677 & 15\% & 36\% \\
50 & 0.394 & 0.546 & 6\% & 20\% \\
100 & 0.349 & 0.499 & 6\% & 21\% \\
200 & -- & -- & 2\% & 16\% \\
400 & -- & -- & 2\% & 13\% \\
\bottomrule
\end{tabular}
\end{adjustbox}
\caption{IBL, random subsets of units (10 draws each; embedding alone). The mixture was not fitted beyond 100 units.}
\label{tab:subsets}
\end{table}

\textbf{Number of units.} Published protocols cluster 10--15 units with $K$ given. \zref{Table}{tab:subsets} grows the
number of IBL units from 10 to 400: both the mixture given $K$ and HDBSCAN degrade, CEED much faster than VICReg-LV,
and the fraction recovered with $K$ unknown falls from 43\% to 13\% for VICReg-LV. Scores on 10 units therefore
overstate how a representation sorts a full probe.

\begin{table}[h!]
\centering
\small
\setlength{\tabcolsep}{4pt}
\begin{adjustbox}{max width=\columnwidth}
\begin{tabular}{lccc}
\toprule
IBL units & $n$ & Embedding & + location \\
\midrule
Template SNR $<$ 8 & 205 & 1.3 & 21.3 (10\%) \\
Template SNR 8--12 & 114 & 7.0 & 39.7 (35\%) \\
Template SNR $\geq$ 12 & 81 & 42.3 & 66.3 (82\%) \\
\midrule
Similar neighbour & 205 & 15.3 & 34.7 (17\%) \\
No similar neighbour & 195 & 35.3 & 92.7 (48\%) \\
\midrule
All & 400 & 50.7 & 127.3 (32\%) \\
\bottomrule
\end{tabular}
\end{adjustbox}
\caption{IBL units recovered by VICReg-LV with $K$ unknown, by group (means over 3 seeds; percentage of the group in
parentheses). SNR: peak-to-peak amplitude of the unit's template in units of the noise s.d. A similar neighbour lies
within 30~$\mu$m, with template cosine similarity $\geq$ 0.7 and amplitude ratio $\leq$ 1.5.}
\label{tab:snr}
\end{table}

\textbf{Why IBL is hard.} Half of the 400 IBL units have a template SNR below 8, and only 10\% of them are recovered;
of the 81 units with an SNR of at least 12, 82\% are (\zref{Table}{tab:snr}). Half of the units also have a neighbour
within 30~$\mu$m with a similar waveform, which neither the location nor the waveform separates well (17\% recovered,
against 48\% without such a neighbour). The IBL labels are curated Kilosort units, so some errors may lie in the
labels rather than in the clustering.

\begin{table*}[t]
\centering
\small
\setlength{\tabcolsep}{4pt}
\begin{adjustbox}{max width=\textwidth}
\begin{tabular}{lccccccc}
\toprule
$s_L$ ($\mu$m) & 5 & 7.5 & 10 & 15 & 20 & 30 & labels \\
\midrule
Simulation & 76.3 & 76.0 & 75.3 & 73.7 & 71.0 & 68.7 & 78.0 \\
IBL & 127.3 & 116.3 & 111.0 & 102.0 & 94.3 & 84.0 & 127.7 \\
\bottomrule
\end{tabular}
\end{adjustbox}
\caption{Scale of the location block: VICReg-LV units recovered with $K$ unknown (means over 3 seeds); labels: both
block scales set from the labels.}
\label{tab:sl}
\end{table*}

\textbf{Location scale.} $s_L$ was chosen as the value that maximises the mean over all simulated encoders and then
fixed. The simulation is insensitive to it between 5 and 10~$\mu$m, whereas IBL, with denser units, prefers the
smallest scale, which matches the value set with labels (\zref{Table}{tab:sl}).

\textbf{Units never seen in training.} On IBL the test units are also used, without labels, for training. When the
encoder is trained only on the other half of the units, it recovers far fewer of the held-out units
(\zref{Table}{tab:hou}): 8.7 instead of 31.0 of 200 at random, and 4.0 instead of 24.7 when the halves are split by
depth. Self-supervised training on the recording to be sorted is therefore part of the method, not a leak of labels.

\begin{table}[h!]
\centering
\small
\setlength{\tabcolsep}{3pt}
\begin{adjustbox}{max width=\columnwidth}
\begin{tabular}{lccc}
\toprule
NAT targets & Probe & Embedding & + location \\
\midrule
one per spike & 0.950 & 11.0 & 63.7 \\
1,000 & 0.954 & 30.7 & 72.7 \\
400 & 0.959 & 27.7 & 71.0 \\
100 ($= K$) & 0.960 & 54.3 & 72.7 \\
one per unit (labels) & 0.983 & 72.0 & 80.3 \\
\midrule
VICReg-LV & 0.970 & 52.8 & 76.3 \\
\bottomrule
\end{tabular}
\end{adjustbox}
\caption{Noise As Targets \citep{bojanowski2017} on the simulation: each spike regresses to a fixed random point on
the sphere, re-assigned per batch with the Hungarian algorithm; the last NAT row assigns one point per unit with
labels \citep{hoffer2018}. Means over 3 seeds.}
\label{tab:nat}
\end{table}

\textbf{Noise as targets.} NAT is the strongest distributional constraint we tested: with one target per spike it
spreads the embedding uniformly over the sphere. Its linear probe stays at 0.950, yet HDBSCAN recovers only 11.0 units
(\zref{Table}{tab:nat}), a further case of decodable but not clusterable. Fewer targets help, and with 100 targets, the
true $K$, NAT matches VICReg-LV, but this leaks $K$. With labels, one target per unit gives an upper bound of 72.0
units (80.3 with location).

\begin{table}[h!]
\centering
\small
\setlength{\tabcolsep}{2.5pt}
\begin{adjustbox}{max width=\columnwidth}
\begin{tabular}{lcccc}
\toprule
Objective & HDBSCAN units & HDBSCAN best & ARI & + location \\
\midrule
VICReg-LV (ours) & 53.0 $\rightarrow$ 64.0 & 56.0 $\rightarrow$ 65.7 & 0.558 $\rightarrow$ 0.686 & 76.3 $\rightarrow$ 77.3 \\
VICReg & 43.3 $\rightarrow$ 50.3 & 50.7 $\rightarrow$ 53.7 & 0.380 $\rightarrow$ 0.520 & 77.7 $\rightarrow$ 77.3 \\
SIGReg & 35.3 $\rightarrow$ 50.7 & 43.7 $\rightarrow$ 56.3 & 0.218 $\rightarrow$ 0.509 & 76.3 $\rightarrow$ 76.7 \\
DINO & 32.0 $\rightarrow$ 38.3 & 46.7 $\rightarrow$ 49.0 & 0.233 $\rightarrow$ 0.304 & 75.3 $\rightarrow$ 75.7 \\
SimCLR, $\tau$ = 0.5 & 32.3 $\rightarrow$ 41.3 & 46.3 $\rightarrow$ 48.3 & 0.317 $\rightarrow$ 0.454 & 77.0 $\rightarrow$ 77.3 \\
SimCLR, $\tau$ = 0.1 & 2.0 $\rightarrow$ 18.0 & 14.0 $\rightarrow$ 39.0 & 0.001 $\rightarrow$ 0.098 & 58.3 $\rightarrow$ 71.3 \\
MoCo v3 & 20.3 $\rightarrow$ 2.7 & 41.0 $\rightarrow$ 9.3 & 0.084 $\rightarrow$ 0.006 & 66.0 $\rightarrow$ 51.3 \\
\bottomrule
\end{tabular}
\end{adjustbox}
\caption{Training length: 30 $\rightarrow$ 90 epochs (3,660 and 10,980 steps), same views and optimiser; simulation,
3 seeds. HDBSCAN at the default setting on $h$.}
\label{tab:e90}
\end{table}

\textbf{Training length.} With 90 instead of 30 epochs the ranking is unchanged and the gap widens
(\zref{Table}{tab:e90}): our method gains 11 units (53.0 to 64.0), the next objectives, SIGReg and VICReg with default
views, reach 50.7 and 50.3. Longer training does not repair contrastive learning: SimCLR at $\tau$ = 0.1 rises to 18.0
units and MoCo v3 degrades to 2.7. With the location block the objectives stay at 75--77 units, apart from SimCLR at
$\tau$ = 0.1 and MoCo v3.

\textbf{Linear probe under drift.} Training the linear probe on the first 80\% of the recording and testing it on the
last 20\%, after the probe has drifted, gives the same accuracies as a random split (0.957--0.971 against
0.953--0.970), so decodability is robust to drift and the difference between objectives lies in clusterability alone.

\textbf{Dimension before clustering.} Our representation is the best at every dimension and barely depends on it
(\zref{Table}{tab:dims}). Several other objectives recover more units on all 128 dimensions (MoCo v3 +13.7, DINO +8.3,
SimCLR at $\tau$ = 0.5 +5.0), so density clustering in the full space is not in itself unreliable. With the location
block, 10--20 components are best for most objectives, and SimCLR at $\tau$ = 0.1 varies erratically with the
dimension.

\textbf{Software.} Python 3.11, PyTorch 2.5.1, scikit-learn 1.9.1 (HDBSCAN, k-means, GMM, logistic regression)
and SpikeInterface 0.105.4. Every result in the paper is produced by the scripts of \zref{Table}{tab:repro}.

\begin{table*}[t]
\centering
\small
\setlength{\tabcolsep}{3pt}
\begin{adjustbox}{max width=\textwidth}
\begin{tabular}{l>{\raggedright\arraybackslash}p{8.2cm}}
\toprule
Result & Script \\
\midrule
\multicolumn{2}{l}{\textit{Method (package \texttt{src/spikessl/})}} \\
Spike extraction and cache & \texttt{extract.py}, \texttt{data.py} \\
Views and augmentations & \texttt{views.py} \\
Encoder and objectives & \texttt{models.py}, \texttt{train.py} (SIGReg: \texttt{contrib\_nc/lejepa.py}) \\
Clustering and metrics & \texttt{cluster.py}, \texttt{metrics.py}; interface \texttt{api.py} \\
\midrule
\multicolumn{2}{l}{\textit{Experiments (\texttt{experiments/}; \texttt{reproduce.py} lists one target per table and figure)}} \\
Simulated recordings & \texttt{stage\_a.py}, \texttt{multisession\_sim.py}, \texttt{scripts/arcface/build\_sim\_train.py} \\
Probe, GMM, HDBSCAN (\zref{Tables}{tab:main}, \zref{}{tab:aug_abl}) & \texttt{scripts/exp\_fair\_eval.py}, \texttt{exp\_linear\_probe.py} \\
k-means columns & \texttt{scripts/exp\_kmeans\_eval.py}, \texttt{ibl/ibl\_kmeans.py} \\
Location block (+loc, \zref{Table}{tab:loc}) & \texttt{scripts/loc\_fixed\_scale.py}, \texttt{exp\_loc\_features.py} \\
IBL training and evaluation & \texttt{scripts/ibl/build\_ibl\_cache.py}, \texttt{train\_ibl.py}, \texttt{eval\_ibl.py} \\
Published representations & \texttt{scripts/baselines/train\_ceed.py}, \texttt{train\_huidurep.py}, \texttt{sim\_baselines\_extra.py} \\
Established sorters & \texttt{scripts/baselines/sorters\_given\_times.py}, \texttt{run\_kilosort4.py} \\
Free embeddings (\zref{Section}{sec:analysis}) & \texttt{scripts/theory/synthetic\_free.py} \\
Spike-level tests (\zref{Figure}{fig:mech}, \zref{Table}{tab:dino}) & \texttt{scripts/theory/exp\_mechanism.py}, \texttt{dino\_by\_rate.py} \\
\zref{Tables}{tab:n1}, \zref{}{tab:n2}, \zref{}{tab:latency} & \texttt{scripts/theory/exp\_nuisance.py} \\
\zref{Figure}{fig:scaling} & \texttt{scripts/exp\_data\_scaling.py} \\
\zref{Figure}{fig:pretrain}, \zref{Table}{tab:hou} & \texttt{scripts/ibl/exp2\_pretrain\_dist.py}, \texttt{finetune\_from\_sim.py}, \texttt{hou\_eval.py} \\
Calibration (\zref{Figure}{fig:calib}) & \texttt{scripts/exp\_calibration.py} \\
\zref{Table}{tab:chronic} & \texttt{scripts/chronic/build\_chronic\_sim.py}, \texttt{exp\_chronic.py} \\
\zref{Table}{tab:dims} & \texttt{scripts/exp\_pca\_dims.py} \\
Gap depth (\zref{Table}{tab:gap}, \zref{Figure}{fig:gap}) & \texttt{scripts/exp\_gap\_depth.py}, \texttt{exp\_gap\_profile.py} \\
Training queues & \texttt{launch/} (shell scripts, one folder per experiment) \\
\bottomrule
\end{tabular}
\end{adjustbox}
\caption{Code that produces each result, as paths in the code repository. Training seeds start at 0 (3--5 seeds per entry, as stated in each
caption); clustering uses \texttt{random\_state} = 0.}
\label{tab:repro}
\end{table*}

\textbf{Code and data.} The code (the \texttt{spikessl} package and every experiment script) is at
\url{https://github.com/spike-sorting-END2END/spikessl}; the trained encoders, the spike caches of the simulated
recordings, the embeddings of the published representations and the result files behind every number are at
\url{https://huggingface.co/datasets/Zihan-Zoe/spikessl}. Encoders trained with SIGReg are released under
CC BY-NC 4.0, as the official LeJEPA code; everything else under MIT (code) and CC-BY-4.0 (data).

\end{document}